\documentclass[letterpaper]{article} %
\usepackage[]{aaai2027}  %
\usepackage[hyphens]{url}  %
\usepackage{graphicx} %
\usepackage{natbib}  %
\usepackage{caption} %
\usepackage{algorithm}
\usepackage{algorithmic}

\usepackage{newfloat}
\usepackage{listings}
\DeclareCaptionStyle{ruled}{labelfont=normalfont,labelsep=colon,strut=off} %
\floatstyle{ruled}
\newfloat{listing}{tb}{lst}{}
\floatname{listing}{Listing}

\usepackage{booktabs}
\usepackage{rotating}

\usepackage{amsthm}
\usepackage{mathtools}
\usepackage{amsfonts}

\newtheorem{theorem}{Theorem}
\newtheorem{lemma}{Lemma}
\newtheorem{proposition}{Proposition}
\newtheorem{corollary}{Corollary}

\theoremstyle{definition}
\newtheorem{definition}{Definition}

\newcommand{\langfmt}[1]{\text{\sf{}#1}}
\NewDocumentCommand{\langref}{m g}{{\langfmt{#1}\IfNoValueF{#2}{#2}}}
\NewDocumentCommand{\langfam}{m m g}{\langfmt{#1$_{#2}$}\IfNoValueF{#3}{#3}}

\definecolor{lightskyblue}{rgb}{0.53, 0.81, 0.98}

\newcommand{\MR}{\text{MR}}
\newcommand{\MC}{\text{MC}}

\usepackage{cleveref}

\usepackage[table]{xcolor}
\definecolor{palette-orange}{HTML}{ff3a20}
\definecolor{palette-green}{HTML}{5b8c5a}
\definecolor{palette-blue}{HTML}{0e79b2}
\definecolor{palette-yellow}{HTML}{f5b700}
\definecolor{palette-dgreen}{HTML}{1e2f23}
\definecolor{palette-purple}{HTML}{331832}
\definecolor{dark gray}{HTML}{808080}
\definecolor{light gray}{HTML}{adadad}
\definecolor{darker gray}{HTML}{606060}

\definecolor{poly-green}{HTML}{dcfce7}
\definecolor{polycon-green}{HTML}{ecfdf5}
\definecolor{quasi-orange}{HTML}{ffedd5}
\definecolor{unkquasi-pink}{HTML}{fee2e2}
\definecolor{neither-red}{HTML}{fecaca}
\definecolor{invalid-gray}{HTML}{e5e7eb}
\definecolor{unk-gray}{HTML}{f3f4f6}

\usepackage[most]{tcolorbox}
\tcbset{
  enhanced,
  frame hidden,
  size=tight,
  left=1pt,
  right=1pt,
  top=1pt,
  bottom=1pt
}

\providecommand{\TCZCellPoly}{\cellcolor{poly-green}\ensuremath{\leq_p}}

\providecommand{\TCZCellNoPolyUnknownQuasi}{\cellcolor{unkquasi-pink}\ensuremath{\not\leq_p\;\leq_q^{?}}}
\providecommand{\TCZCellNoPolyUnknownQuasiConditional}{\cellcolor{unkquasi-pink}\ensuremath{\not\leq_p^{\ast}\;\leq_q^{?}}}
\providecommand{\TCZCellNoPolyQuasi}{\cellcolor{quasi-orange}\ensuremath{\not\leq_p\;\leq_q}}

\providecommand{\TCZCellUnknownPolyQuasi}{\cellcolor{quasi-orange}\ensuremath{\leq_p^{?}\;\leq_q}}
\providecommand{\TCZCellUnknownBoth}{\cellcolor{unk-gray}\ensuremath{?}}
\providecommand{\TCZCellNoQuasi}{\cellcolor{neither-red}\ensuremath{\not\leq_q}}
\providecommand{\TCZCellInvalid}{\cellcolor{invalid-gray}\ensuremath{=}}

\providecommand{\TCZOperationPoly}{\cellcolor{poly-green}\ensuremath{\checkmark}}
\providecommand{\TCZOperationPolyConditional}{\cellcolor{polycon-green}\ensuremath{\checkmark^{\ast}}}
\providecommand{\TCZOperationNoPoly}{\cellcolor{neither-red}\ensuremath{\bullet}}
\providecommand{\TCZOperationNoPolyConditional}{\cellcolor{unkquasi-pink}\ensuremath{\circ}}
\providecommand{\TCZOperationUnknown}{\cellcolor{unk-gray}\ensuremath{?}}

\providecommand{\CO}{\langfmt{CO}}
\providecommand{\VA}{\langfmt{VA}}
\providecommand{\CE}{\langfmt{CE}}
\providecommand{\IM}{\langfmt{IM}}
\providecommand{\EQ}{\langfmt{EQ}}
\providecommand{\SE}{\langfmt{SE}}
\providecommand{\CT}{\langfmt{CT}}
\providecommand{\ME}{\langfmt{ME}}
\providecommand{\CD}{\langfmt{CD}}
\providecommand{\FO}{\langfmt{FO}}
\providecommand{\SFO}{\langfmt{SFO}}
\providecommand{\NOTC}{\ensuremath{\neg\langfmt{C}}}
\providecommand{\ANDC}{\ensuremath{\wedge\langfmt{C}}}
\providecommand{\ANDBC}{\ensuremath{\wedge\langfmt{BC}}}
\providecommand{\ORC}{\ensuremath{\vee\langfmt{C}}}
\providecommand{\ORBC}{\ensuremath{\vee\langfmt{BC}}}

\usepackage{tikz}
\usetikzlibrary{arrows,arrows.meta,bending,positioning,patterns,patterns.meta,calc,decorations.pathreplacing, external,backgrounds}
\usepackage{multirow}
\usepackage{makecell}
\usepackage{subcaption}

\nocopyright
\title{A Tractable Circuit Zoo}
\author{
    David Kahdian, Oliver Broadrick, Guy Van den Broeck, Renato Geh
}
\affiliations{
    Computer Science Department, University of California, Los Angeles\\

404 Westwood Plaza, Engineering VI\\
Los Angeles, CA 90095 USA \\
    dkahdian@ucla.edu, \{obroadrick,guyvdb,renatolg\}@cs.ucla.edu
}

\begin{document}

\maketitle

\begin{abstract}
Representations of Boolean functions are subject to a tradeoff between their succinctness and tractability for queries and transformations.
There has been much progress in our understanding in recent years with the introduction of new representation languages and powerful techniques for their analysis, but results in the area remain scattered with no unified picture of the state of things.
We present an online \emph{Tractable Circuit Zoo}, a website cataloging known representations and giving a systematic view of their relations in terms of succinctness and tractability. 
The Zoo is complete with thorough references to the literature, performs simple automated reasoning (e.g., using the transitivity of succinctness), and has an interface for open-source contributions.
While building the Zoo,
we found that a number of open problems may be solved using known techniques.
Specifically, we prove unconditionally that (i) numerous languages do not support polynomial-time bounded conjunction, bounded disjunction, or existential quantification, (ii) fixing a vtree can lead to an exponential increase in the size of structured decomposable circuits, (iii) free binary decision diagrams (FBDDs) are not more succinct than compressed sentential decision diagrams (cSDDs), and (iv) the quasipolynomial simulation of structured circuits by ordered binary decision diagrams can be modified to guarantee that circuits respecting the same vtree are mapped to decision diagrams respecting the same variable order.
In this paper, we describe the website and its features, give the central definitions underlying the Zoo, and prove the new results that are included in it.
\end{abstract}

\begin{links}
    \link{The Zoo}{https://circuitzoo.net}
\end{links}

\section{Introduction}

Boolean functions are one of the most basic objects in computer science, and many applications demand their efficient representation, manipulation, and querying.
However, the \emph{succinctness} of a representation is usually in tension with its \emph{tractability} for manipulation and querying.
Research on \emph{tractable circuits} rigorously studies representation languages along these lines
and finds applications in SAT solvers and model counters \citep{huang2007language}, database query processing \citep{jha2011knowledge}, formal methods \citep{bryant1995binary}, probabilistic graphical models \citep{chavira2005compiling}, probabilistic and logic programming \citep{problog,holtzen2020scaling}, explainable AI \citep{huang2022tractable}, causality \citep{wang2023compositional}, quantum simulation \citep{vinkhuijzen2026knowledge}, and generative model control \citep{zhang2023tractable}.

A lot of progress has been made in recent years, with the introduction of new representation languages as well as powerful techniques for their analysis, though a systematic and up-to-date picture of the area is missing.
However, any static picture will quickly be out of date as progress continues.
We present an online
\emph{Tractable Circuit Zoo} which catalogs numerous representation languages and their relations in terms of succinctness and tractability, complete with thorough references to the literature.
The Zoo visualizes a database of languages and relations and can be updated as the state of knowledge changes.
The Zoo also supports some simple automated reasoning, allowing users to easily visualize the consequences of hypothetical relations or new results.
The project is open-source\footnote{A repository is available at https://github.com/circuitzoo/tcz.} and has a user interface for making contributions directly through the website.

We additionally find that there are a number of gaps in the literature that can be filled by proving new results using known ideas.
Using the connection between \langref{DNNF}{s} and communication complexity theory \citep{bova2016knowledge}, we prove unconditional negative results on the tractability of bounded conjunction, bounded disjunction, and existential quantification for numerous representation languages.
We also show that the known simulations of structured decomposable circuits by variants of ordered binary decision diagrams may be modified to guarantee that circuits respecting the same vtree $T$ are mapped to decision diagrams respecting the same variable order.
We prove unconditionally that changing the vtree of a structured decomposable circuit can require an exponential increase in its size.
We resolve the succinctness relation between \langref{cSDD} and \langref{FBDD} using an argument similar to that of \citet{bova2016sdds}.
Finally, to reason formally about languages that fix a vtree or order, we describe a natural extension of the succinctness relation to \emph{classes} of representation languages, allowing a unified comparison of common classes in the literature.

\section{A Brief History of Tractable Circuits}\label{sec:history}

The Zoo organizes more than forty years of work on tractable circuits. Key ideas originate somewhat independently from different research communities spanning complexity theory, formal verification, and artificial intelligence.

The intractability of simple reasoning problems on general representations like Boolean formulas and circuits was formalized in the 1970s via the theory of NP-completeness \citep{cook1971complexity,levin1973universal}.
Meanwhile, applications demand efficient reasoning. One broad approach to solving hard problems is to \emph{compile} an intractable representation into a more tractable one and then solve the problem on the more tractable representation.

One important such tractable representation is the \emph{ordered binary decision diagram} (\langref{OBDD}), introduced by \citet{bryant1986graph}.
\langref{OBDD}{s} have been greatly influential in applications such as logic synthesis and formal verification \citep{bryant91,minato96,malik88}.
Bryant's contribution in part was to identify a useful suite of operations and show that \langref{OBDD}{s} efficiently support them all. \langref{OBDD}{s} are exactly \emph{oblivious read-once branching programs}. Whereas the former term is more common in contexts where the representation is thought of as a data structure, the latter term defines the representation using standard notions from computational complexity theory in which the representation is regarded as a model of computation.
Even before the introduction of \langref{OBDD}{s} by Bryant, read-once branching programs were studied in this complexity theoretic sense and strong lower bounds (on their size for certain functions) were proven \citep{vzak1984exponential}. The excellent monograph by \citet{wegener2000branching} gives a unified picture of the state of knowledge on \langref{OBDD}{s} and related models around the turn of the century.

Meanwhile in artificial intelligence, \emph{knowledge compilation} \citep{selman1991knowledge,selman1996knowledge} was being investigated as an approach to solving hard reasoning problems; the idea is to take a propositional knowledge base on which reasoning is hard and compile it into some other representation on which reasoning is easier.
\citet{darwiche2001decomposable,darwiche2001tractable} then introduced Boolean circuit classes (\langref{DNNF}, \langref{d-DNNF}) that are more succinct than \langref{OBDD} yet retain tractability for some important operations.
The seminal paper by \citet{darwiche2002knowledge} presented a systematic comparison of all the aforementioned representation languages (among others) in terms of their relative succinctness and tractability.
This line of work has since seen the introduction of a number of interesting new languages \citep{pipatsrisawat2008new}, some of which accomplish nearly the same tractability as \langref{OBDD}{s} but are nonetheless more succinct \citep{darwiche2011sdd,capelli2026canonical}.
Moreover, a relationship between tractable circuit classes and communication complexity theory has been established \citep{pipatsrisawat2010lower,beame2015new}, culminating in a general and robust form of the connection proved by \citet{bova2016knowledge} and allowing for unconditional results on the relative succinctness of different languages.

The area is under active development.
Novel circuit classes have just recently been discovered \citep{capelli2026canonical}, and many open questions remain \citep{darwiche2002knowledge,amarilli2020connecting,vinall2024structured}.

\section{Representation Languages,\\ Succinctness, and Tractability}\label{sec:defs}

We now present the central definitions in the study of tractable representations of Boolean functions: representation languages, succinctness and translatability, and tractability.
We adopt general definitions, following \citet{fargier2013towards}.

\subsubsection{Representation Languages.}
For a finite set $X$ of Boolean variables, we write $\{0,1\}^X$ for the set of assignments to $X$. A Boolean function is a function of the form $f:\{0,1\}^X\to\{0,1\}$. We will write $\{0,1\}^n$ when the variables are indexed by $[n]$, where $[n]=\{1,\ldots,n\}$.

Let $\mathcal{F}$ denote the set of all Boolean functions over finite variable sets.
An alphabet $\Sigma$ is a finite set of symbols. A \emph{representation language} $(R,I)$ over $\Sigma$ is a set $R\subseteq \Sigma^*$ of \emph{representations} together with an \emph{interpretation function} $I:R\to \mathcal{F}$ that associates to each $r\in R$ the function $I(r)$ that $r$ \emph{represents}.
The \emph{size} of $r\in R$, denoted $|r|$, is its number of symbols.
For a representation language $A=(R_A,I_A)$ we abuse notation and write $a\in A$ to mean $a\in R_A$.

\subsubsection{Succinctness and Translatability.}
Let $A$ and $B$ be representation languages.
For $a\in A$ and $b\in B$ we say $a$ and $b$ are \emph{equivalent}, written $a\equiv b$, if they represent the same function.
We say $A$ is \emph{at least as succinct as} $B$, written $A\le B$, if there exists a polynomial $p$ such that for every $b\in B$ there is an equivalent $a\in A$ such that $|a|\le p(|b|)$.
We say $B$ is \emph{translatable} to $A$ ($B$ compiles to $A$ for short), written $B\succeq A$ (or $A\preceq B$), if there exists a polynomial-time Turing machine that maps every $b\in B$ to an equivalent $a\in A$.
We also consider relaxations of succinctness and translatability in which polynomial bounds are replaced by quasipolynomial bounds. We write $\le_q$ and $\preceq_q$ for these relations. Recall that while a polynomial is a function in $n^{O(1)}$, a quasipolynomial is one in $n^{\log^{O(1)}(n)}$.

\subsubsection{Tractability.}
For a \emph{query} $Q:\mathcal{F}^k\to\Gamma^*$ and a representation language $A=(R_A,I_A)$, the $(Q,A)$-problem is: given $a_1,\dots,a_k\in A$ compute $Q(I_A(a_1),\dots,I_A(a_k))$. Here, $\Gamma$ is an output alphabet used to encode the query's answer.
We say $Q$ \emph{is tractable for} $A$ (equivalently, $A$ \emph{supports} Q) if the $(Q,A)$-problem is computable in polynomial time in the input size.

For a \emph{transformation} $T:\mathcal{F}^k\to\mathcal{F}$ and a representation language $A=(R_A,I_A)$, we define the $(T,A)$-problem as follows: given $a_1,\ldots,a_k\in A$ compute $a\in A$ such that $I_A(a)=T(I_A(a_1),\ldots,I_A(a_k))$. We say $T$ \emph{is tractable in} $A$ if the $(T,A)$-problem is computable in polynomial time in the input size.

Some operations are not neatly classified as either a query or a transformation as defined above. These may take auxiliary inputs such as partial assignments or clauses, or may have their running time measured in terms of input and output length (e.g., model enumeration).
See \Cref{full-tables} for the individual operations.

\subsection{Central Representation Languages}\label{sec:langs}

We now introduce the representation languages that appear in the Zoo.
These include classical representations such as \langref{CNF}{s}, \langref{DNF}{s}, prime implicants (\langref{IP}) and prime implicates (\langref{PI}).
In this section, we focus on briefly defining the representation languages that live between
\langref{OBDD}{s} and \langref{DNNF}{s}, giving pointers to where fully formal definitions may be found.

\subsubsection{\langref{\textbf{BDD}}{s}.}
A binary decision diagram (\langref{BDD}, \citealt{akers78})---or branching program (\langref{BP}, \citealt{lee59})---is a DAG with a single source node.
Each non-sink node is labeled by a variable and has two outgoing edges, one labeled by $0$ and the other by $1$.
Each sink is labeled by $0$ or $1$.
A \langref{BDD} computes a Boolean function: On an input assignment to the Boolean variables, begin at the source node.
Check the assigned value of the variable labeling the current node and proceed along the outgoing edge labeled by that value; repeat until a sink is reached and output the value labeling that sink.
An \langref{FBDD} (free \langref{BDD}) or read-once \langref{BP} is a \langref{BDD} such that each variable labels at most one node on any source-to-sink path \citep{wegener2000branching}.
An \langref{OBDD} (ordered \langref{BDD}) or oblivious read-once \langref{BP} is an \langref{FBDD} such that there is some order $\pi$ of the variables such that the variables labeling any source-to-sink path appear in the order $\pi$ \citep{bryant1986graph}.
A nondeterministic \langref{FBDD} (\langref{nFBDD}) is an \langref{FBDD} which may additionally contain \emph{guess} nodes with two unlabeled outgoing edges. On input $x$ the machine outputs $1$ iff there is some sequence of choices of outgoing edge to follow at the guess nodes such that a $1$-sink is reached.
An unambiguous nondeterministic \langref{FBDD} (\langref{uFBDD}) is an \langref{nFBDD} with the property that on any input there is at most one sequence of nondeterministic choices that leads to a $1$-sink.
\langref{nOBDD} and \langref{uOBDD} are defined analogously. See \citet{wegener2000branching} and \citet{amarilli2020connecting} for precise definitions of each of these representation languages.

\subsubsection{\langref{\textbf{NNF}}{s}.}
An \langref{NNF} (negation normal form; also called a De Morgan circuit) is a Boolean circuit with fan-in two $\lor$- and $\land$-gates whose input gates are literals (variables or their negations) or Boolean constants.
Each node $v$ in a circuit computes a function $f_v:\{0,1\}^X\to\{0,1\}$ defined in the usual way.
The \emph{scope} of $v$, denoted $X_v$, is the set of variables appearing in the subcircuit rooted at $v$.
An \langref{NNF} is \emph{decomposable} if each $\land$-gate $v=u\land w$ in it satisfies $X_{u}\cap X_{w}=\emptyset$.
A decomposable \langref{NNF} is called a \langref{DNNF} \citep{darwiche2001decomposable}.
An \langref{NNF} is \emph{deterministic} if each $\lor$-gate $v=u\lor w$ in it satisfies $f^{-1}_{u}(1)\cap f^{-1}_{w}(1)=\emptyset$; in words, $u$ and $w$ are mutually exclusive.
A deterministic \langref{DNNF} is called a \langref{d-DNNF} \citep{darwiche2001tractable}.
A decision node is a $\lor$-gate of the form $v= (x\land \alpha) \lor (\lnot x \land \beta)$,
where $x$ is a variable, and $\alpha$ and $\beta$ are subcircuits.
A decision \langref{DNNF}, called a \langref{dec-DNNF}, is a \langref{DNNF} where every $\lor$-gate is a decision node \citep{huang2007language}.

An \langref{NNF} is \emph{structured decomposable} if there exists a rooted binary tree $T$ (called a \emph{vtree}) whose leaves are in bijection with the variables such that for every $\land$-gate $v=u\land w$ in the \langref{NNF}, there exists an internal node $t$ of $T$ with children $t_\ell$ and $t_r$ satisfying $X_u \subseteq X_{t_\ell}$ and $X_w \subseteq X_{t_r}$ where $X_{t_\ell}$ and $X_{t_r}$ denote the set of variables labeling leaves of $T$ appearing beneath $t_\ell$ and $t_r$ respectively. A structured decomposable \langref{NNF} is called an \langref{SDNNF}; a deterministic \langref{SDNNF} is called a \langref{d-SDNNF}; a decision \langref{SDNNF} is called a \langref{dec-SDNNF} \citep{pipatsrisawat2008new}.
For any vtree $T$,
\langfam{SDNNF}{T} is the representation language consisting of all \langref{SDNNF}{s} respecting $T$.
For a fixed vtree $T$, \langfam{SDNNF}{T} can only represent finitely many functions.
We therefore also define \langfam{SDNNF}{T} for a family of vtrees $T=(T_n)_{n\in \mathbb{N}}$;
see \Cref{sec:infinite-vtrees}.
\langfam{d-SDNNF}{T} is defined analogously.

This convention extends to \langref{OBDD} variants: for any total order $\pi$, \langfam{OBDD}{\pi} is the set of \langref{OBDD}{s} respecting $\pi$.

\subsubsection{Generalizations of \langref{OBDD}{s}.}
Sentential decision diagrams (\langref{SDD}{s}, \citealt{darwiche2011sdd}) generalize the binary decisions of \langref{OBDD}{s} to \emph{sentential} decisions of the form $\bigvee_i(p_i\land s_i)$, where the \emph{primes} $p_i$ and \emph{subs} $s_i$ respect the left and right subtrees of a vtree node, respectively, and the primes must partition all assignments to the variables of the left subtree.
An \langref{SDD} is compressed (\langref{cSDD}) if, in each decision, subs are distinct functions. See \cref{app:csdd-fbdd} for formal definitions.

Tree decision diagrams (\langref{TDD}{s}, \citealt{capelli2026canonical}) enforce a different syntactic restriction on \langref{SDNNF}{s} to achieve determinism. Unlike \langref{OBDD}{s} and \langref{TDD}{s}, one cannot generally reduce an \langref{SDD} to its canonical form with polynomial size blowup. The languages \langfam{SDD}{T}, \langfam{cSDD}{T}, and \langfam{TDD}{T} are defined analogously to \langfam{SDNNF}{T}.

\begin{figure}
    \centering%
    \tikzset{
      tcz export node/.style={,fill=white,minimum width=10mm, minimum height=7.5mm, inner xsep=3.5pt, inner ysep=2pt, align=center, font=\Large\bfseries,draw=black!35,},
      tcz export edge/.style={draw=black!55, line width=.55pt}
    }\centering%
    \resizebox{0.47\textwidth}{!}{
    \begin{tikzpicture}
\node[tcz export node] (tczn1) at (15.47,10.35) {\langref{NNF}};
\node[tcz export node] (tczn2) at (13.561,10.35) {\langref{DNNF}};
\node[tcz export node] (tczn3) at (13.606,4.75) {\langref{nFBDD}};
\node[tcz export node] (tczn4) at (12.379,9.2) {\langref{SDNNF}};
\node[tcz export node] (tczn5) at (11.045,6.9) {\langfam{SDNNF}{T}};
\node[tcz export node] (tczn6) at (10.5,10.35) {\langref{d-DNNF}};
\node[tcz export node] (tczn7) at (12.318,2.3) {\langref{nOBDD}};
\node[tcz export node] (tczn8) at (11.015,0) {\langfam{nOBDD}{\pi}};
\node[tcz export node] (tczn9) at (10.576,4.75) {\langref{uFBDD}};
\node[tcz export node] (tczn10) at (8.97,9.2) {\langref{d-SDNNF}};
\node[tcz export node] (tczn11) at (7.288,6.9) {\langfam{d-SDNNF}{T}};
\node[tcz export node] (tczn12) at (7.636,10.35) {\langref{dec-DNNF}};
\node[tcz export node] (tczn13) at (7.682,4.75) {\langref{FBDD}};
\node[tcz export node] (tczn14) at (8.97,2.3) {\langref{uOBDD}};
\node[tcz export node] (tczn15) at (7.227,0) {\langfam{uOBDD}{\pi}};
\node[tcz export node] (tczn16) at (1.591,8.05) {\langref{SDD}};
\node[tcz export node] (tczn17) at (1.545,5.75) {\langfam{SDD}{T}};
\node[tcz export node] (tczn18) at (0,3.45) {\langref{cSDD}};
\node[tcz export node] (tczn19) at (0,0) {\langfam{cSDD}{T}};
\node[tcz export node] (tczn20) at (5.833,9.2) {\langref{dec-SDNNF}};
\node[tcz export node] (tczn21) at (3.924,6.9) {\langfam{dec-SDNNF}{T}};
\node[tcz export node] (tczn22) at (5.939,2.3) {\langref{OBDD}};
\node[tcz export node] (tczn23) at (2.924,4.6) {\langref{TDD}};
\node[tcz export node] (tczn24) at (3.894,0) {\langfam{OBDD}{\pi}};
\node[tcz export node] (tczn25) at (1.864,1.15) {\langfam{TDD}{T}};
\node[tcz export node] (tczn26) at (15.5,8.05) {\langref{CNF}};
\node[tcz export node] (tczn27) at (15.5,4.6) {\langref{PI}};
\node[tcz export node] (tczn28) at (13.379,0) {\langref{DNF}};
\node[tcz export node] (tczn29) at (15.409,0) {\langref{IP}};
        \begin{scope}[on background layer]
\draw[tcz export edge, {Stealth}-{Square}] (tczn1) -- (tczn26);
\draw[tcz export edge, {Square}-{Stealth}] (tczn27) -- (tczn26);
\draw[tcz export edge, {Stealth}-] (tczn16) -- (tczn18);
\draw[tcz export edge, {Stealth}-{Square}] (tczn18) -- (tczn22);
\draw[tcz export edge, {Square}-{Stealth}] (tczn19) -- (tczn18);
\draw[tcz export edge, {Stealth}-{Square}] (tczn6) -- (tczn10);
\draw[tcz export edge, {Stealth}-{Square}] (tczn2) -- (tczn6);
\draw[tcz export edge, {Bar}-{Stealth}] (tczn9) -- (tczn6);
\draw[tcz export edge, {Stealth}-{Square}] (tczn6) -- (tczn12);
\draw[tcz export edge, {Square}-{Stealth}] (tczn11) -- (tczn10);
\draw[tcz export edge, {Bar}-{Stealth}] (tczn16) -- (tczn10);
\draw[tcz export edge, {Stealth}-{Square}] (tczn4) -- (tczn10);
\draw[tcz export edge, {Bar}-{Stealth}] (tczn14) -- (tczn10);
\draw[tcz export edge, {Square}-{Stealth}] (tczn20) -- (tczn10);
\draw[tcz export edge, {Stealth}-{Bar}] (tczn11) -- (tczn17);
\draw[tcz export edge, {Stealth}-{Square}] (tczn5) -- (tczn11);
\draw[tcz export edge, {Square}-{Stealth}] (tczn21) -- (tczn11);
\draw[tcz export edge, {Bar}-{Stealth}] (tczn15) -- (tczn11);
\draw[tcz export edge, {Stealth}-{Square}] (tczn28) -- (tczn29);
\draw[tcz export edge, {Square}-{Stealth}] (tczn28) -- (tczn8);
\draw[tcz export edge, {Bar}-{Stealth}] (tczn3) -- (tczn2);
\draw[tcz export edge, {Square}-{Stealth}] (tczn2) -- (tczn1);
\draw[tcz export edge, {Stealth}-{Square}] (tczn2) -- (tczn4);
\draw[tcz export edge, {Stealth}-{Square}] (tczn9) -- (tczn13);
\draw[tcz export edge, {Stealth}-{Square}] (tczn13) -- (tczn22);
\draw[tcz export edge, {Bar}-{Stealth}] (tczn13) -- (tczn12);
\draw[tcz export edge, {Stealth}-{Square}] (tczn3) -- (tczn7);
\draw[tcz export edge, {Stealth}-{Square}] (tczn3) -- (tczn9);
\draw[tcz export edge, {Stealth}-{Bar}] (tczn4) -- (tczn7);
\draw[tcz export edge, {Square}-{Stealth}] (tczn14) -- (tczn7);
\draw[tcz export edge, {Stealth}-{Square}] (tczn7) -- (tczn8);
\draw[tcz export edge, {Stealth}-{Square}] (tczn22) -- (tczn24);
\draw[tcz export edge, {Stealth}-{Bar}] (tczn25) -- (tczn24);
\draw[tcz export edge, {Stealth}-{Square}] (tczn21) -- (tczn24);
\draw[tcz export edge, {Stealth}-{Square}] (tczn19) -- (tczn24);
\draw[tcz export edge, {Stealth}-{Square}] (tczn15) -- (tczn24);
\draw[tcz export edge, {Stealth}-{Square}] (tczn16) -- (tczn17);
\draw[tcz export edge, {Square[open]}-{Stealth}] (tczn19) -- (tczn17);
\draw[tcz export edge, {Square}-{Stealth}] (tczn5) -- (tczn4);
\draw[tcz export edge, {Stealth}-{Bar}] (tczn5) -- (tczn8);
\draw[tcz export edge, {Stealth}-{Square}] (tczn9) -- (tczn14);
\draw[tcz export edge, {Square}-{Stealth}] (tczn22) -- (tczn14);
\draw[tcz export edge, {Square}-{Stealth}] (tczn15) -- (tczn14);
\draw[tcz export edge, {Bar}-{Stealth}] (tczn22) -- (tczn23);
\draw[tcz export edge, {Stealth}-{Square}] (tczn20) -- (tczn22);
\draw[tcz export edge, -{Stealth}] (tczn25) -- (tczn17);
\draw[tcz export edge, {Square}-{Stealth}] (tczn25) -- (tczn23);
\draw[tcz export edge, {Stealth}-] (tczn16) -- (tczn23);
\draw[tcz export edge, {Square}-{Stealth}] (tczn20) -- (tczn12);
\draw[tcz export edge, {Stealth}-{Square}] (tczn20) -- (tczn21);
\draw[tcz export edge, {Square}-{Stealth}] (tczn15) -- (tczn8);
        \end{scope}

    \end{tikzpicture}}

    \caption{\textbf{Graph of} (some of the) \textbf{representation languages in the Zoo showing their relative succinctness.} %
    Arrowheads indicate compilation with polynomially bounded size increase. A bar indicates quasipolynomial compilation. A square indicates only exponential compilation.%
    }
    \label{fig:graph}
\end{figure}
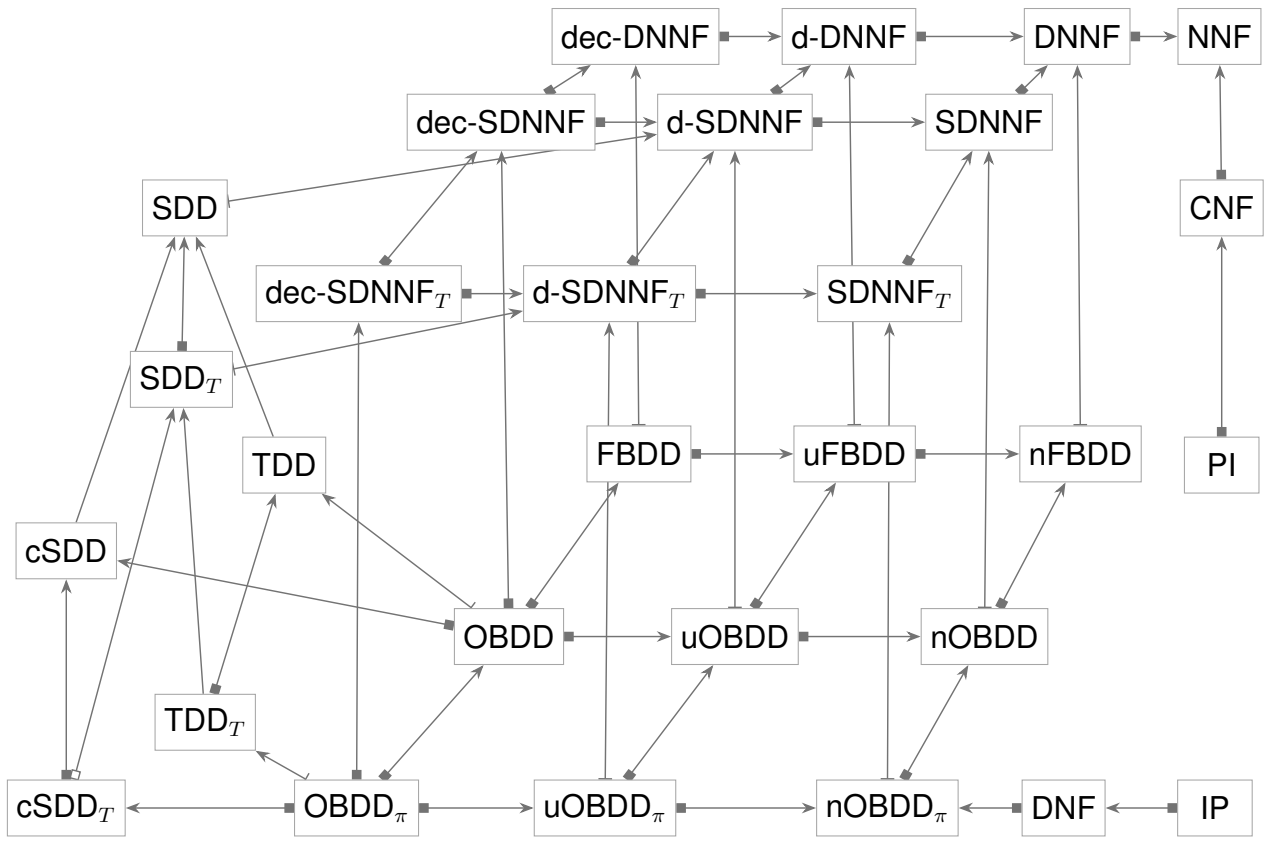

\subsection{Classes of Representation Languages}\label{sec:classes}

It is useful to differentiate between the representation languages $\langref{OBDD}$ (all \langref{OBDD}{s}) and $\langfam{OBDD}{\pi}$ (\langref{OBDD}{s} respecting the specific order $\pi$). Indeed, such a distinction is made by \citet{darwiche2002knowledge}.
For example, $\langref{OBDD}$ is more succinct, but only $\langfam{OBDD}{\pi}$ supports efficient conjunction.
For the same reasons, the analogous distinction is useful for languages with vtrees (e.g., $\langref{SDNNF}$ versus $\langfam{SDNNF}{T}$).

However, there is a subtlety.\footnote{This subtlety was inconsequential for \citet{darwiche2002knowledge} since $\langfam{OBDD}{\pi}$ was the only such language.}
How do $\langfam{OBDD}{\pi}$ and $\langfam{SDNNF}{T}$ compare in succinctness?
The question is ambiguous: its answer depends on the particular choice of $\pi$ and $T$.
Indeed, there exist $\pi$ and $T$ such that some functions have small $\langfam{OBDD}{\pi}$ size but exponential $\langfam{SDNNF}{T}$ size (see \Cref{sec:vtree}).
Of course, for those familiar, the fact that comes to mind is that
for every order $\pi$ there exists a vtree $T$ such that $\langfam{OBDD}{\pi}$ compiles in linear time to $\langfam{SDNNF}{T}$, namely the right-linear vtree corresponding to $\pi$.
This suggests a natural definition of succinctness and translatability for languages such as $\langfam{OBDD}{\pi}$ and $\langfam{SDNNF}{T}$.
Formally, we regard $\langfam{OBDD}{\pi}$ as a placeholder for the \emph{class} of all languages $\langfam{OBDD}{\pi}$ obtained by varying $\pi$.
We then
say one such class compiles to another if each member of the first compiles to \emph{some} member of the second.
This defines translatability between \emph{classes} of languages, and a succinctness relation for classes may be defined similarly.
We also say a class of representation languages supports a query/transformation if \emph{every} member of the class supports the query/transformation.
(Formal definitions are in \Cref{app:classes}.)

These definitions behave quite nicely.
First, if we regard ordinary representation languages (such as $\langref{OBDD}$) as singleton classes (i.e., $\{\langref{OBDD}\}$) then all the key relations (succinctness, translatability, and query/transformation tractability) on the classes behave identically to the relations on the non-classes (see \Cref{prop:singleton} in \Cref{app:classes}).
For this reason, we use the same symbols $\le$/$\preceq$ for succinctness/translatability between representation languages and classes of representation languages.
Moreover, many intuitive results may now be stated in a common formal language.
For example, $\langfam{OBDD}{\pi}\ge \langref{OBDD}$, $\langfam{SDNNF}{T}\ge \langref{SDNNF}$, $\langfam{OBDD}{\pi}\ge \langfam{SDNNF}{T}$, and $\langfam{d-SDNNF}{T}\ge \langfam{SDNNF}{T}$.
There are also some more subtle examples such as $\langfam{TDD}{T}\ge \langfam{SDD}{T}$
in which the \langref{SDD} vtree corresponding to any \langref{TDD} vtree is not the same vtree \citep{capelli2026canonical}.

In the Zoo, we thus formally regard every representation language as a \emph{class} of representation languages (albeit, often a singleton).
The formal definitions of classes, their central relations, and some basic properties are all given in \Cref{app:classes}.
Because the usual behavior is obtained on singletons, this choice of formalism is all but hidden from a new visitor of the Zoo, but nonetheless allows the seamless incorporation of all the key languages in a mathematically precise system.

\section{The Zoo}\label{sec:website}

The Zoo is a community-maintained, interactive knowledge base of various representation languages, together with their succinctness, translatability, and tractability properties. It provides visualizations, an automated reasoner, and an interface for exploring hypothetical claims and contributing new results.

\subsection{Exploring the Zoo}

At the time of writing, the Zoo contains 30 representation languages and classes, 8 queries, and 8 transformations. Of the 2,220 claim units concerning succinctness and operation tractability, 154 remain open. The propagator inferred 1,657 of the closed claim units (80.2\%).

The knowledge base contains descriptions of representation languages, their relationships, and their tractability properties; with each entry showing their available justifications, citations,
and assumptions.

The Zoo provides both a graphical view (similar to \Cref{fig:graph}) and a matrix view. The Zoo distinguishes polynomial and quasipolynomial succinctness results and translatability results. Separate tables display query and transform tractability, following the style of \citet{darwiche2002knowledge}. Clicking on a node, edge, or cell reveals all associated information, including descriptions, references, and relevant complexity-theoretic assumptions. Full definitions and tables are given in \Cref{full-tables}.

\subsection{The Propagator}\label{sec:propagator}

Many results in the tractable circuits literature follow as immediate corollaries of other results. To avoid recording each such result manually, we implement a simple \emph{propagator} that derives facts from facts already recorded in the knowledge base.

Our propagator uses inference rules following from basic propositions such as the transitivity of succinctness. Another rule is query-by-compiling: if $\langref{A}\succeq \langref{B}$ and $\langref{B}$ supports query $Q$, then $\langref{A}$ supports $Q$ as well. Further rules relate the tractability of different operations within a language. Contrapositives of these rules can allow us to infer negative results.

Propagation is a two-phase process. First, a Datalog engine computes the closure of the recorded facts under its inference rules. Second, a proof writer selects human-readable certificates, with a preference for unconditional proofs and explicitly recorded facts.

For example, the propagator derives that \langfam{d-SDNNF}{T} supports sentential entailment. It first infers tractability of model counting via compilation to \langref{d-DNNF}. Together with the tractability of bounded conjunction for \langfam{d-SDNNF}{T}, this implies tractability of sentential entailment: $f\models g$ iff $f$ and $f\land g$ have the same number of models (over the union of their variables).

Derived entries are distinguished by a striped background and accompanied by a deterministically generated proof sketch. Many such results are already stated explicitly in the literature, so the count of derived entries measures the coverage of the propagator rather than mathematical novelty. \Cref{app:propagator} provides the basic inference rules together with proofs of soundness, and also provides the details of the propagator algorithm.

\subsection{Sandbox Mode and Contributing}

Perhaps the most important feature of the Zoo is \emph{sandbox mode}, which allows users to add or modify languages and claims and immediately inspect their consequences via the propagator. Additionally, the propagator can reveal when there is a contradiction between existing claims and proposed new claims. This provides a consistency check on the knowledge base.

By means of an automatically drafted pull request to the Zoo's GitHub repository, or via a direct contribution, users may submit their contributions. Changes are incorporated only after maintainers review and approve their mathematical justifications and references.

\subsubsection{Bolstering the initial Zoo population.}
Propagation recovers consequences of recorded facts, including results already in the literature. In the remainder of this paper, we give mathematical arguments for additional results, largely by leveraging known techniques. In \Cref{sec:simulation,sec:fbdd-vs-csdd} we establish new succinctness and translatability relations. Meanwhile, in \Cref{sec:vtree,sec:conjunctions,sec:disjunction}, we establish new unconditional lower bounds. We also clarify the tradeoffs that come from fixing structure and imposing determinism by connecting to communication complexity (see \Cref{sec:cc}).
\section{Order-Preserving Simulation}\label{sec:simulation}

\citet{beame_2013} first established a quasipolynomial compilation from \langref{dec-DNNF} to \langref{FBDD}. To achieve this compilation, decision nodes can be left alone; the challenge is to remove $\land$-gates. \citet{beame_2013} accomplished this by \emph{stacking} the children: the 1-sinks of the ``light'' child (i.e. the child with fewer $\land$-gates in its subgraph) can be redirected to the root of the ``heavy'' child.

\citet{beame2015new} and \citet{amarilli2020connecting} observed that allowing (either unambiguous or fully nondeterministic) $\lor$-nodes does not break the simulation, proving compilation from \langref{d-DNNF} and \langref{DNNF} to \langref{uFBDD} and \langref{nFBDD}, respectively. To make the output follow an order when the input is structured decomposable, \citet{Bollig_2018} adjusted the definition of ``light'' and ``heavy'' to compare, roughly speaking, the \emph{total} count of $\land$-gates per vtree node. However, their simulation has the property that two circuits with the same vtree may end up being mapped to \langref{OBDD}{s} respecting different variable orders.

We prove that the simulation can be adjusted further such that two circuits respecting the same vtree $T$ will always be compiled into an ordered binary decision diagram respecting the same order $\pi(T)$.
Specifically, we change the definition of light and heavy to be based on the count of vtree leaf nodes instead of the number of $\land$-nodes.
As a consequence, we obtain
quasipolynomial translatability from structured to ordered \emph{classes}. This simulation also has the potential to be practically consequential since certain binary transformations (e.g. conjunction) are only tractable if the circuits follow a common order.

\begin{theorem} \label{thm:commonorder}

For every (infinite) vtree $T$, there exists an order $\pi$ on $\mathbb{N}$ such that $\langfam{nOBDD}{\pi}\le_q \langfam{SDNNF}{T}$ and $\langfam{uOBDD}{\pi}\le_q \langfam{d-SDNNF}{T}$.
\end{theorem}

The quasipolynomial succinctness relations can also be replaced by quasipolynomial translatability, given sufficient uniformity of $T$.
The proof is in \Cref{app:simulation}.

\section{$\langref{FBDD}$ versus $\langref{cSDD}$}\label{sec:fbdd-vs-csdd}

\citet[Corollary 4.4]{beame2015new} proved that certain functions have polynomial \langref{FBDD} size, but only exponential \langref{SDD} size. By contrast, the \emph{weighted sum} function has exponential \langref{FBDD} size \citep{savicky1996large,savicky2000read,wegener2000branching} but polynomial \langref{SDD} size \citep[Corollary 3]{Bollig_2018}. An analogous separation for \langref{cSDD}{s} has not been established.

Meanwhile, \citet{bova2016sdds} separates \langref{cSDD} from \langref{OBDD} using the \emph{generalized hidden weighted bit} function.
The idea is to take the hidden weighted bit function which requires large \langref{OBDD} size but has a small \langref{SDD}.
Then one introduces some auxiliary variables (calling the resulting function the \emph{generalized hidden weighted bit} function) so that it becomes easy to construct a small even \langref{cSDD}, while retaining the \langref{OBDD} lower bound.

We apply Bova's idea to the weighted sum function to obtain the \emph{generalized weighted sum} function that has small \langref{cSDD} size but exponentially larger \langref{FBDD}.

Let $x=(x_1,\ldots,x_n)$ be Boolean variables and let $y_i^b$, for $i\in[n]\cup\{*\}$ and $b\in\{0,1\}$, be $2n+2$ fresh selector variables. Let $p$ be the smallest prime greater than $n$, and define
\[
S(x)=\sum_{j=1}^n jx_j \pmod p.
\]

The \emph{generalized weighted sum} function is
\begin{align*}
\text{GWS}_n(x,y)=
\bigvee_{\substack{i\in[n]\\b\in\{0,1\}}}
\bigl((S(x)=i)\land(x_i=b)\land y_i^b\bigr)\\
\lor
\bigvee_{b\in\{0,1\}}
\bigl((S(x)\notin[n])\land(x_1=b)\land y_*^b\bigr).
\end{align*}

\begin{theorem}\label{thm:csdd-fbdd}
The generalized weighted sum function
$\mathrm{GWS}_n:\{0,1\}^{3n+2}\to\{0,1\}$
has \langref{cSDD} size $O(n^3)$ and \langref{FBDD} size
$2^{\Omega(n)}$.
\end{theorem}

In terms of the succinctness relation, this shows $\langref{FBDD}\not\le \langref{cSDD}$, and indeed $\{\langref{FBDD}\}\not\le \{\langfam{cSDD}{T}\}$.
\Cref{app:csdd-fbdd} contains a rigorous proof; the core observation is that the predicates $(S(x)=i)\land(x_i=b)$, together with the analogous predicates for $S(x)\notin[n]$, partition the assignments to $x$ after omitting unsatisfiable predicates. Each predicate has an \langref{OBDD} of size $O(n^2)$ that tracks the running sum modulo $p$ in the order $x_1, \ldots, x_n$ and hence a small \langref{cSDD} respecting a common right-linear vtree.

Using these predicates as primes, and the selector variables as subs, gives a compressed sentential decision separating $x$ from $y$. By contrast, conditioning $y_i^b=b$ for every $i\in[n]\cup\{*\}$ recovers the weighted sum function. This yields the \langref{FBDD} lower bound.

\section{Communication Complexity}\label{sec:cc}

Our remaining results rely on a connection between \langref{DNNF}{s} and communication complexity theory. We recall the necessary definitions; see \citet{kushilevitz_nisan} and \citet{rao2020communication} for background.

Let $X$ be a set of Boolean variables and $f:\{0,1\}^X\to\{0,1\}$ a Boolean function.
For a partition $\Pi=(\Pi_0,\Pi_1)$ of $X$, a $\Pi$-rectangle is a set of the form $R=S\times T$ where $S\subseteq \{0,1\}^{\Pi_0}$ and $T\subseteq\{0,1\}^{\Pi_1}$.
We identify elements $x\in \{0,1\}^X$ with elements $(x_0,x_1)\in \{0,1\}^{\Pi_0}\times \{0,1\}^{\Pi_1}$ in the natural way.
A \emph{$b$-cover of $f$ wrt $\Pi$} is a set of $\Pi$-rectangles $R_1,\ldots,R_k$ such that $f^{-1}(b)=\bigcup_{i=1}^kR_i$.
The size of a $b$-cover is its number of rectangles.
The \emph{$b$-cover number of $f$ wrt $\Pi$}, denoted $C^{\Pi}_b(f)$, is the minimum size of a $b$-cover of $f$ wrt $\Pi$.
A \emph{$b$-tiling of $f$ wrt $\Pi$} is a $b$-cover $R_1,\ldots,R_k$ of $f$ wrt $\Pi$ such that $f^{-1}(b)=\bigsqcup_{i=1}^kR_i$ where $\bigsqcup$ denotes disjoint union.
The \emph{$b$-tiling number of $f$ wrt $\Pi$}, denoted $\chi^{\Pi}_b(f)$, is the minimum size of a $b$-tiling of $f$ wrt $\Pi$.
For a set $X$ of $n$ variables, a partition $\Pi=(\Pi_0,\Pi_1)$ of $X$ is \emph{balanced} if $|\Pi_b| \geq n/3$ for both $b=0,1$.
For any vertex $v$ in a vtree $T$, the \emph{partition induced by $v$} is the partition $(X_v,X\backslash X_v)$.

One may relate the \langref{(d-)SDNNF} size of a function to its tiling/cover numbers. The following theorem is a special case of a more general, robust connection \citep{bova2016knowledge}.

For a representation language $A$ and Boolean function $f$, we write $A(f)$ for the minimum size of an $A$-representation computing $f$, with $A(f)=\infty$ if no representation exists.

\begin{theorem}[\citet{pipatsrisawat2010lower,bova2016knowledge}]\label{thm:cc}
Let $f:\{0,1\}^X\to\{0,1\}$ be a Boolean function, $T$ a vtree over $X$, and $\Pi$ a partition induced by $T$. Then, $\langfam{d-SDNNF}{T}(f)\ge \chi_1^\Pi(f)$ and $\langfam{SDNNF}{T}(f)\ge C_1^\Pi(f)$.
\end{theorem}

\Cref{thm:cc} and its more general forms \citep{bova2016knowledge} have turned out to be a most powerful tool for answering questions about tractable circuits \citep{beame2015new,bova2016knowledge,de2023characterizing,de2021lower,vinall2024structured,leland2026hardness} including arithmetic variants \citep{de2021compilation,loconte2024subtractive,WangAAAI25}.
In \Cref{sec:vtree,sec:conjunctions,sec:disjunction}, we use these connections to prove unconditional exponential lower bounds that answer questions about succinctness and transformation tractability.

\section{Fixing a Vtree Causes Blowup}\label{sec:vtree}

It is well known that the variable order of an \langref{OBDD} can dramatically influence its size \citep{wegener2000branching}, and vtrees hold an analogous influence on the size of structured decomposable circuits \citep{pipatsrisawat2010lower,darwiche2011sdd}.
However, the strongest formulation of a result capturing this fact is missing from the literature.

Although efficient algorithms are known in special cases \citep{zhang2025restructuring}, restructuring a given circuit to a target vtree is in general NP-hard \citep{khosravi2019tractable}.
\citet{pipatsrisawat2010lower} have shown that certain functions have polynomial-size \langref{SDNNF}{s} with respect to one vtree but exponential-size \langref{SDNNF}{s} with respect to another.
We prove the following theorem.

\begin{theorem}\label{thm:vtree}
For any vtree $T$ over $n$ Boolean variables $X$, there is a function $f:\{0,1\}^X\to\{0,1\}$ such that $f$ is computable by an \langref{OBDD} of size $O(n)$ but any $\langfam{SDNNF}{T}$ computing $f$ has size $2^{\Omega(n)}$.
\end{theorem}

This separation is optimal in the sense that any Boolean function depending on $n$ variables requires \langref{OBDD} size $\Omega(n)$ and every Boolean function on $n$ variables is computable by an $\langfam{SDNNF}{T}$ of size $2^{O(n)}$ (for any $T$).

In terms of succinctness, we have $\{\langfam{SDNNF}{T}\} \not \le \{\langref{OBDD}\}$. That is, for every vtree $T$, $\langfam{SDNNF}{T} \not \le \langref{OBDD}$.
In particular, we have the following corollary, indeed also with an exponential separation, by the transitivity of succinctness (\Cref{prop:transitivity} in \Cref{app:propagator}).

\begin{corollary} \label{batch-claim-1}
If $\langref{A}$ and $\langref{B}$ satisfy $\langref{B}\le \langref{OBDD}$ and $\langfam{SDNNF}{T}\le \langref{A}$, then $\langref{A}\not\le \langref{B}$. In particular, $\langref{A} \not \leq_q \langref{B}$ for every $\langref{A} \in \{$\langref{DNF}, \langref{IP}, \langref{MODS}, \langfam{OBDD}{\pi}, \langfam{nOBDD}{\pi}, \langfam{uOBDD}{\pi}, \langfam{SDNNF}{T}, \langfam{d-SDNNF}{T}, \langfam{dec-SDNNF}{T}, \langfam{cSDD}{T}, \langfam{TDD}{T} $\}$ and $B \in \{$\langref{OBDD}, \langref{uOBDD}, \langref{nOBDD}, \langref{FBDD}, \langref{uFBDD}, \langref{nFBDD}, \langref{dec-DNNF}, \langref{d-DNNF}, \langref{DNNF}, \langref{dec-SDNNF}, \langref{d-SDNNF}, \langref{SDNNF}, \langref{TDD}, \langref{SDD}, \langref{cSDD}, \langref{NNF}$\}$.
\end{corollary}

The proof of \Cref{thm:vtree} is given in \Cref{app:vtree}. The idea is to find some vertex of $T$ that induces a balanced partition of the variables, each part having a constant fraction of the variables. Then there are simple functions---e.g., the \emph{equality} or \emph{set disjointness} functions---that require exponential-size rectangle covers with respect to the balanced partition but are nonetheless easily computable by small \langref{OBDD}{s} in an appropriate order.

\section{Bounded Disjunctions}\label{sec:disjunction}

We now consider the problem of disjoining representations.
$\langfam{OBDD}{\pi}$, $\langfam{SDD}{T}$, and $\langfam{TDD}{T}$ all support efficient bounded disjunction because they each support efficient conjunction and negation.
Languages such as \langref{DNNF}, \langref{nFBDD}, $\langfam{nOBDD}{\pi}$, $\langfam{SDNNF}{T}$, and \langref{DNF} all trivially support even unbounded disjunction because they allow nondeterministic $\lor$-gates.

When representations do not support conjunction and negation and do not allow fully nondeterministic $\lor$-gates, the situation becomes less clear.
\citet{vinall2024structured} has shown that the disjunction of two \langfam{d-SDNNF}{T}{s} will generally require a superpolynomial (at least quasipolynomial) increase in size. (Whether there can be an exponential increase remains an open problem.) His proof immediately implies the analogous result for \langfam{uOBDD}{\pi}.

When the input circuits are structured decomposable but may respect different vtrees, we are not aware of any other results in the literature, even conditional.
We show that the blowup can be exponential, (i) even when the output is allowed to be nondeterministic (but still structured), and (ii) even when the output is allowed to be unstructured (but still deterministic).
This settles the (in)tractability of bounded disjunction for all remaining languages under consideration.
To cover all languages, we need two different lower bounds.

\subsubsection{Small \langref{OBDD}{s} whose disjunction requires large \langref{SDNNF}}

Building on work by \citet{hromkovivc2000tradeoffs,hromkovivc2003power}, \citet{bollig2001restricted} considered the following function.
Let $X$ be $n^2$ Boolean variables corresponding to an $n\times n$ matrix. Let $\MR_n,\MC_n:\{0,1\}^X\to\{0,1\}$ be given by $\MR_n(x)=1$ iff each row is monochromatic (all ones or all zeros) and $\MC_n(x)=1$ iff each column is monochromatic.
Using \Cref{thm:cc} we show the following.

\begin{theorem}\label{thm:disjunction-is-hard-SDNNF}
$\MR_n$ and $\MC_n$ are each computable by an \langref{OBDD} of size $O(n^2)$ but any \langref{SDNNF} computing $\MR_n\lor \MC_n$ has size $2^{\Omega(n)}$.
\end{theorem}

The small \langref{OBDD}{s} follow from reading variables row-by-row or column-by-column. For the lower bound, one may construct a large fooling set. See \Cref{app:disjunction} for details.

We immediately obtain the following.

\begin{corollary}
Any representation language $\langref{A}$ such that $\langref{SDNNF}\le \langref{A}$ and $\langref{A}\le \langref{OBDD}$ is not tractable for bounded disjunction. In particular, the following languages are not tractable for bounded disjunction: \langref{OBDD}, \langref{uOBDD}, \langref{nOBDD}, \langref{SDNNF}, \langref{d-SDNNF}, \langref{dec-SDNNF}, \langref{TDD}, \langref{SDD}, and \langref{cSDD}.
\end{corollary}

\subsubsection{Small \langref{OBDD}{s} whose disjunction requires large \langref{d-DNNF}}

\newcommand{\RT}{\text{RT}}
\renewcommand{\CT}{\text{CT}}

\citet{bova2016knowledge} show an exponential lower bound on the \langref{d-DNNF} size of the \emph{Sauerhoff function} \citep{sauerhoff2003approximation}.  This function is the disjunction of two functions $f$ and $g$ on an $n\times n$ Boolean matrix, computing the parity of the number of rows (resp. columns) whose sums are divisible by three. Each function admits a small \langref{OBDD} in the corresponding row-by-row or column-by-column order.

\begin{theorem}[\citet{bova2016knowledge,sauerhoff2003approximation}]\label{thm:disjunction-is-hard-d-DNNF}
Let $X$ be a set of $n^2$ Boolean variables.
There exist Boolean functions $f,g:\{0,1\}^X\to\{0,1\}$ such that $f$ and $g$ are each computable by size $O(n^2)$ \langref{OBDD}{s} but any \langref{d-DNNF} computing $f\lor g$ has size $2^{\Omega(n)}$.
\end{theorem}

While not explicitly stated by \citet{bova2016knowledge}, the intractability of bounded disjunction of \langref{d-DNNF}{s} follows immediately from \Cref{thm:disjunction-is-hard-d-DNNF}.

\begin{corollary}
Any representation language $\langref{A}$ such that $ \langref{d-DNNF} \le \langref{A}$ and $\langref{A} \le \langref{OBDD}$ is not tractable for bounded disjunction. In particular, \langref{d-DNNF} and \langref{uFBDD} are not tractable for (bounded) disjunction.
\end{corollary}

For languages allowing an efficient decision on a fresh variable $y$, tractable singleton forgetting would imply tractable bounded disjunction, since
\[
    \exists y.\big((y\land f)\lor(\lnot y\land g)\big)
    \equiv f\lor g.
\]
We use this observation to establish intractability of existential quantification for several languages and classes in \Cref{app:existential-quantification}.

Finally, results on the (in)tractability of several other transformations (forgetting, unbounded conjunction, and unbounded disjunction) for several representation languages all follow from very basic arguments, which may be considered folklore. For completeness, we write them and provide proofs in \Cref{app:other}.

\section{Bounded Conjunctions}\label{sec:conjunctions}

Conjoining tractable circuits is a central operation, for example, underlying bottom-up knowledge compilation as well as conditioning in tractable probabilistic models.
Structured decomposable circuits respecting the same vtree may be efficiently conjoined.
When structured decomposable circuits respect different vtrees, computing their conjunction as a decomposable circuit is NP-hard \citep{khosravi2019tractable}.
\citet[Corollary 6.27]{Capelli_2016} proves unconditionally that the conjunction of four \langref{DNNF}{s} requires exponentially larger \langref{DNNF} size in general. The proof uses expander graphs. Via a simpler argument, we prove that the conjunction of even two \langref{DNNF}{s} requires exponential blowup in general.

\begin{theorem}\label{thm:conjunction-is-hard}
Let $X$ be a set of $n^2$ Boolean variables.
There exist Boolean functions $f,g:\{0,1\}^X\to\{0,1\}$ such that $f$ and $g$ are each computable by size $O(n^2)$ \langref{OBDD}{s} but any \langref{DNNF} computing $f\land g$ has size $2^{\Omega(n)}$.
\end{theorem}

The proof of \Cref{thm:conjunction-is-hard} is given in
\Cref{app:conjunction}. It uses the well-studied indicator
function for permutation matrices, $\text{PERM}_n:\{0,1\}^{n^2}\to\{0,1\}$
\citep{krause1988exponential,jukna1989effect,krause1991separating,wegener2000branching}, which is known to have \langref{DNNF} size $2^{\Omega(n)}$ \citep{de2020lower}.

The key observation is that $\text{PERM}_n$ is the conjunction of two functions, one checking that each row contains exactly one $1$ and the other checking that each column contains exactly one $1$. Both functions admit small \langref{OBDD}{s}, albeit with respect to different variable orders.

Finally, we obtain the following corollary.

\begin{corollary}
If a representation language $\langref{A}$ satisfies $\langref{A}\le \langref{OBDD}$ and $\langref{DNNF}\le \langref{A}$, then $\langref{A}$ is not tractable for bounded conjunction. In particular, the following representation languages are not tractable for bounded conjunction: \langref{OBDD}, \langref{uOBDD}, \langref{nOBDD}, \langref{FBDD}, \langref{uFBDD}, \langref{nFBDD}, \langref{dec-DNNF}, \langref{d-DNNF}, \langref{DNNF}, \langref{dec-SDNNF}, \langref{d-SDNNF}, \langref{SDNNF}, \langref{TDD}, \langref{SDD}, and \langref{cSDD}.

\end{corollary}

\section{Conclusion}\label{sec:conc}

We presented a Tractable Circuit Zoo that collects representation languages for Boolean functions together with their succinctness relationships and tractability properties.
To compare representation languages in a unified way, we presented some novel technical definitions.
This formal framework enabled the development of a simple \emph{propagator} that derives facts and detects inconsistencies in the knowledge base.
Finally, to bolster the Zoo's initial population, we proved a number of novel technical results that close gaps in the literature.

The Zoo is ready to accommodate additional languages, such as weakly decomposable circuits, finite automata, nearest-neighbor representations, as well as additional operations such as sampling, approximate counting, literal quantification, and variants of model enumeration.
Another interesting direction is to formalize the Zoo's results in Lean, which would enable machine-checked certificates and, potentially, verified implementations of tractable operations.

We hope the Zoo may serve as a useful tool for the community.

\section*{Acknowledgements}\label{sec:ack}

We thank the attendees of Dagstuhl Seminar 26221 for fruitful discussion and feedback.
We are grateful to Alan Joel for several helpful discussions.

This work was funded in part by the DARPA CLARA program under Agreement No. HR0011269E224, and gifts from Cisco Research, Qualcomm, and Amazon.

\section*{AI Use}\label{sec:ai-use}

AI tools were used to assist in implementing code in the Zoo.
Mathematical content was developed by the human authors, and the paper is written by the human authors.
There is one exception; the idea in \Cref{lem:compatible-assignment} was suggested by an AI tool.

\bibliography{aaai2027}

\clearpage
\setcounter{figure}{0}
\renewcommand{\thefigure}{A\arabic{figure}}
\setcounter{table}{0}
\renewcommand{\thetable}{A\arabic{table}}
\setcounter{algorithm}{0}
\renewcommand{\thealgorithm}{A\arabic{algorithm}}
\setcounter{equation}{0}
\renewcommand{\theequation}{A\arabic{equation}}
\setcounter{theorem}{0}
\renewcommand{\thetheorem}{A\arabic{theorem}}
\setcounter{proposition}{0}
\renewcommand{\theproposition}{A\arabic{proposition}}
\setcounter{definition}{0}
\renewcommand{\thedefinition}{A\arabic{definition}}
\setcounter{lemma}{0}
\renewcommand{\thelemma}{A\arabic{lemma}}
\setcounter{corollary}{0}
\renewcommand{\thecorollary}{A\arabic{corollary}}
\renewcommand{\CT}{\langfmt{CT}}

\appendix
\crefalias{section}{appendix}

\section{Infinite Vtrees}\label{sec:infinite-vtrees}

For any finite vtree $T$, the language $\langfam{SDNNF}{T}$ is able to represent only finitely many Boolean functions; it cannot represent functions on more variables than appear in $T$.
To allow the language $\langfam{SDNNF}{T}$ to represent any Boolean function, we allow $T=(T_n)_{n\in \mathbb{N}}$ to be a family of vtrees, where $T_n$ has leaf set $[n]$, which we call an \emph{infinite vtree}. Moreover, to guarantee that $\langfam{SDNNF}{T}$ still supports efficient conjunction, we also require that the finite vtrees in such a family are mutually compatible in the sense that if a circuit respects $T_n$ it also respects $T_{m}$ for all $m\ge n$.
A circuit respects $T$ if it respects $T_n$ for some $n\in\mathbb{N}$.

\section{Classes of Representation Languages}\label{app:classes}

\setcounter{proposition}{1}

A \emph{class} of representation languages is a nonempty set of representation languages.

Let $\mathcal{A}$ and $\mathcal{B}$ be classes of representation languages.
We say $\mathcal{B}$ is \emph{translatable to} $\mathcal{A}$, denoted $\mathcal{B}\succeq \mathcal{A}$, if for every $\langref{B}\in \mathcal{B}$ there exists an $\langref{A}\in \mathcal{A}$ such that $\langref{B}\succeq \langref{A}$.
We say $\mathcal{A}$ is \emph{at least as succinct as} $\mathcal{B}$, written $\mathcal{A}\le \mathcal{B}$, if for every $\langref{B}\in \mathcal{B}$ there exists an $\langref{A}\in \mathcal{A}$ such that $\langref{A}\le \langref{B}$.
For a query $Q$ (respectively, transformation $T$), we say $\mathcal{A}$ is \emph{tractable for $Q$} if every $\langref{A}\in \mathcal{A}$ is tractable for $Q$ (respectively, $T$).

It is easy to see from the definitions that regarding a representation language as a class of representation languages (consisting of a single language), one recovers exactly the same behavior of the succinctness, translatability, and tractability relations.

\begin{proposition}\label{prop:singleton}
For representation languages $\langref{A}$ and $\langref{B}$ and a query or transformation $Q$, the following hold.
\begin{itemize}
\item $\langref{A}\le \langref{B}$ iff $\{\langref{A}\}\le \{\langref{B}\}$.
\item $\langref{A}\preceq \langref{B}$ iff $\{\langref{A}\}\preceq \{\langref{B}\}$.
\item $\langref{A}$ supports $Q$ iff $\{\langref{A}\}$ supports $Q$.
\end{itemize}
\end{proposition}

Polynomial bounds are relaxed to quasipolynomial bounds in the natural way to obtain the relations $\le_q$ and $\preceq_q$.

\section{The Propagator}\label{app:propagator}

This section describes the \emph{Propagator} that automatically infers and proves results in the Zoo.
We first state the inference rules used and justify their soundness via several basic lemmas, and then present the algorithm itself.

\subsection{Inference Rules and their Soundness}\label{app:ar-lemmas}

Let $\mathcal{A}$, $\mathcal{B}$, and $\mathcal{C}$ be classes of representation languages and $Q$ a query.
The propagator uses the following general inference rules.

\medskip

\noindent
\resizebox{\columnwidth}{!}{\boxed{
\begin{aligned}
(1)\quad&
\mathcal{A} \leq \mathcal{B},\;
\mathcal{B} \leq \mathcal{C}
\;\vdash\;
\mathcal{A} \leq \mathcal{C} \\[4pt]
(2)\quad&
\mathcal{A} \preceq \mathcal{B},\;
\mathcal{B} \preceq \mathcal{C}
\;\vdash\;
\mathcal{A} \preceq \mathcal{C} \\[4pt]
(3)\quad&
\mathcal{A} \leq \mathcal{B},\;
\mathcal{A} \not\leq \mathcal{C}
\;\vdash\;
\mathcal{B} \not\leq \mathcal{C} \\[4pt]
(4)\quad&
\mathcal{A} \preceq \mathcal{B},\;
\mathcal{A} \not\preceq \mathcal{C}
\;\vdash\;
\mathcal{B} \not\preceq \mathcal{C} \\[4pt]
(5)\quad&
\mathcal{A} \succeq \mathcal{B},\;
\mathcal{B} \text{ supports } Q
\;\vdash\;
\mathcal{A} \text{ supports } Q \\[4pt]
(6)\quad&
\mathcal{A} \succeq \mathcal{B},\;
\mathcal{A} \text{ does not support } Q
\;\vdash\;
\mathcal{B} \text{ does not support } Q \\[4pt]
(7)\quad&
\mathcal{A} \text{ does not support } Q,\;
\mathcal{B} \text{ supports } Q
\;\vdash\;
\mathcal{A} \not\succeq \mathcal{B}
\end{aligned}
}}

\medskip

We also use the immediate implication $\mathcal A\preceq\mathcal B\Rightarrow \mathcal A\leq\mathcal B$ and its contrapositive.

The soundness of these inference rules follows from basic lemmas which we prove next. In particular, it is easy to check that the soundness of rules (1)--(4) follows from \Cref{prop:transitivity}, and the soundness of rules (5)--(7) from \Cref{prop:querybycompiling}.

\begin{proposition}\label{prop:transitivity}
The relations $\leq$ and $\preceq$ on classes of representation languages are transitive.
\end{proposition}

\begin{proof}
Suppose $\mathcal{A}\le\mathcal{B}$ and $\mathcal{B}\le\mathcal{C}$. By definition of $\mathcal{B}\le\mathcal{C}$, for every $\langref{C}\in \mathcal{C}$ there exists a $\langref{B}\in \mathcal{B}$ such that $\langref{B}\le \langref{C}$. Then by definition of $\mathcal{A}\le\mathcal{B}$, there exists an $\langref{A}\in \mathcal{A}$ such that $\langref{A}\le \langref{B}$. Let $p$ and $q$ be the polynomials promised by the definitions of $\langref{A}\le \langref{B}$ and $\langref{B}\le \langref{C}$. Then for every $c\in \langref{C}$ there is an equivalent $b\in \langref{B}$ with $|b|\le q(|c|)$. And, there is an equivalent $a\in \langref{A}$ such that $|a|\le p(|b|)$. Thus $a$ is equivalent to $c$ and satisfies $|a|\le p(q(|c|))$. Since $p\circ q$ is a polynomial, we are done. The proof for $\preceq$ is analogous.
\end{proof}

\begin{proposition}
\label{prop:querybycompiling}
Suppose $\mathcal{A} \succeq \mathcal{B}$ and $\mathcal{B}$ supports query $Q$. Then $\mathcal{A}$ supports $Q$.
\end{proposition}

\begin{proof}
Consider some $\langref{A}\in \mathcal{A}$. By definition of $\mathcal{A} \succeq \mathcal{B}$, there exists some $\langref{B}\in \mathcal{B}$ such that $\langref{A} \succeq \langref{B}$. Since $\mathcal{B}$ supports $Q$, indeed $\langref{B}$ supports $Q$.
On an input $a\in \langref{A}$ to the $(Q,\langref{A})$-problem, first compile to an equivalent $b\in \langref{B}$ and then solve the $(Q,\langref{B})$-problem on $b$. This yields the same solution as the $(Q,\langref{A})$-problem on $a$ since a query depends only on the represented function and $a$ and $b$ are equivalent. This takes polynomial time by $\langref{A} \succeq \langref{B}$.
\end{proof}

\subsection{The Algorithm}\label{app:ar-algorithm}

Propagation begins with a simple distinction: claims manually entered by a contributor are called \emph{authored}, while \emph{derived} claims must follow from authored claims and possibly other derived claims. The algorithm has two jobs: discovering facts; and drafting short, human-readable proof sketches, including citations and assumptions.

For performance purposes, we split propagation into two engines: a Datalog fact-finder and a custom proof writer. The proof writer finds human-readable certificates for the facts identified by Datalog.

Note that succinctness and translatability results are tracked separately.
Polynomial-time translatability does imply polynomial succinctness, but the converse might not hold. Crucially, query-by-compiling and its contrapositives require polynomial-time translatability; polynomial-size representations do not suffice.

\subsubsection{Candidate discovery.} The Datalog engine computes the closure of recorded facts under the inference rules. The resulting facts are ``candidates'' for selection.

In the following rules, $\mathsf{Le}(A,B)$ denotes
$B\leq A$, while $\mathsf{TransP}(A,B)$ denotes
$A\succeq B$. The negated relations are denoted by
$\mathsf{NotLe}$ and $\mathsf{NotTransP}$,
respectively. A few representative rules are:
\begin{footnotesize}
\begin{align*}
\mathsf{Le}(A,C)&\texttt{:-}
    \mathsf{Le}(A,B),\mathsf{Le}(B,C),\\
\mathsf{NotLe}(X,Y)&\texttt{:-}
    \mathsf{Le}(C,X),\mathsf{NotLe}(C,D),
    \mathsf{Le}(Y,D),\\
\mathsf{Le}(A,B)&\texttt{:-}
    \mathsf{TransP}(A,B),\\
\mathsf{Supports}(A,q)&\texttt{:-}
    \mathsf{TransP}(A,B),\mathsf{Supports}(B,q),\\
\mathsf{NotSupports}(B,q)&\texttt{:-}
    \mathsf{TransP}(A,B),\mathsf{NotSupports}(A,q),\\
\mathsf{NotTransP}(B,A)&\texttt{:-}
    \mathsf{Supports}(A,q),\mathsf{NotSupports}(B,q).
\end{align*}
\end{footnotesize}

\Cref{tab:operation-lemmas} gives the full list of operation lemmas. We check each of these lemmas and their contrapositives. These all follow straightforwardly from definitions; see \citet{darwiche2002knowledge}.
\begin{table}[t]
\centering
\scriptsize
\caption{Operation lemmas used by the Propagator}
\label{tab:operation-lemmas}
\begin{tabular}{@{}p{0.47\columnwidth}@{\hspace{0.04\columnwidth}}p{0.47\columnwidth}@{}}
\toprule
\multicolumn{1}{l}{Lemma} & \multicolumn{1}{l}{Lemma} \\
\midrule
\langfmt{CO}, \langfmt{CD} \(\Rightarrow\) \langfmt{ME}
  & \langfmt{CO}, \langfmt{CD} \(\Rightarrow\) \langfmt{CE} \\
\langfmt{VA}, \langfmt{CD} \(\Rightarrow\) \langfmt{IM}
  & \langfmt{EQ} \(\Rightarrow\) \langfmt{CO} \\
\langfmt{EQ} \(\Rightarrow\) \langfmt{VA}
  & \langfmt{SE} \(\Rightarrow\) \langfmt{EQ} \\
\langfmt{CT} \(\Rightarrow\) \langfmt{CO}
  & \langfmt{CT} \(\Rightarrow\) \langfmt{VA} \\
\langfmt{IM} \(\Rightarrow\) \langfmt{VA}
  & \langfmt{CE} \(\Rightarrow\) \langfmt{CO} \\
\langfmt{ME} \(\Rightarrow\) \langfmt{CO}
  & \langfmt{\(\wedge\)C} \(\Rightarrow\) \langfmt{\(\wedge\)BC} \\
\langfmt{\(\vee\)C} \(\Rightarrow\) \langfmt{\(\vee\)BC}
  & \langfmt{FO} \(\Rightarrow\) \langfmt{SFO} \\
\langfmt{CD}, \langfmt{\(\vee\)BC} \(\Rightarrow\) \langfmt{SFO}
  & \langfmt{\(\neg\)C}, \langfmt{\(\wedge\)C} \(\Rightarrow\) \langfmt{\(\vee\)C} \\
\langfmt{\(\neg\)C}, \langfmt{\(\vee\)C} \(\Rightarrow\) \langfmt{\(\wedge\)C}
  & \langfmt{\(\neg\)C}, \langfmt{\(\wedge\)BC} \(\Rightarrow\) \langfmt{\(\vee\)BC} \\
\langfmt{\(\neg\)C}, \langfmt{\(\vee\)BC} \(\Rightarrow\) \langfmt{\(\wedge\)BC}
  & \langfmt{\(\neg\)C}, \langfmt{CO} \(\Rightarrow\) \langfmt{VA} \\
\langfmt{\(\neg\)C}, \langfmt{VA} \(\Rightarrow\) \langfmt{CO}
  & \langfmt{\(\neg\)C}, \langfmt{CE} \(\Rightarrow\) \langfmt{IM} \\
\langfmt{\(\neg\)C}, \langfmt{IM} \(\Rightarrow\) \langfmt{CE}
  & \langfmt{\(\neg\)C}, \langfmt{\(\wedge\)BC}, \langfmt{CO} \(\Rightarrow\) \langfmt{SE} \\
\langfmt{\(\wedge\)BC}, \langfmt{FO} \(\Rightarrow\) \langfmt{CD}
  & \langfmt{CT}, \langfmt{\(\wedge\)BC} \(\Rightarrow\) \langfmt{SE} \\
\bottomrule
\end{tabular}
\end{table}

Once facts and rules are properly encoded into first-order logic, a Datalog engine is used to identify the closure. Note that the engine is oblivious to assumptions; preferring proofs without assumptions is left to the proof-writer.

\subsubsection{Certificate Selection.} The goal of certificate selection is to pick a human-readable justification for each derived fact (as sketched in \Cref{alg:certification}).

We distinguish \emph{unconditional} proofs from \emph{conditional} proofs, which depend on complexity-theoretic assumptions. We prefer unconditional proofs to conditional ones.

An \emph{authored} fact is explicitly recorded in the knowledge base, and comes explicitly from the literature with a citation. A \emph{derived} fact is inferred by the propagator. When writing certificates, authored facts are preferred.

To formalize this preference order, let
\[
O_1=\{\mathit{authored}\},\,
O_2=\{\mathit{authored},\mathit{derived}\}
\]
be the valid origins, and let
\[
\begin{aligned}
\Phi_{\mathrm c}&=\{\mathit{unconditional}\},\\
\Phi_{\mathrm d}&=\{\mathit{unconditional},
 \mathit{conditional}\}
\end{aligned}
\]
be the valid phases.

Throughout this section, let \(T\) be the set of candidate facts and \(\Pi\) a partial map from facts to their certificates.  Each certificate records its origin and phase.  For \(\alpha\in\{\mathrm c,\mathrm d\}\) and
\(i\in\{1,2\}\), define the \emph{reducer} $\rho_{\alpha,i}(\Pi)$ which filters out any facts not allowed in the current algorithm stage.

The reducers are applied in the order below:
\[
\textsc{Reducers}=\langle
\rho_{\mathrm c,1},\rho_{\mathrm c,2},
\rho_{\mathrm d,1},\rho_{\mathrm d,2},
\rangle .
\]

\begin{algorithm}[t]
\caption{Certificate selection}
\label{alg:certification}
\begin{algorithmic}[1]
\raggedright
\STATE \textbf{function} \textsc{Certify}(\(T\))
\STATE \(\Pi\leftarrow\) map of authored facts to their certificates
\STATE \textbf{for each} \(\rho\in\textsc{Reducers}\), in order:
\STATE \hspace{\algorithmicindent}\(\Gamma\leftarrow\rho(\Pi)\)
\STATE \hspace{\algorithmicindent}\(U\leftarrow\{f\in T\setminus\operatorname{dom}(\Pi): \textsc{Witness}(f,\Gamma)\neq\bot\}\)
\STATE \hspace{\algorithmicindent}\textbf{while} \(U\neq\emptyset\):
\STATE \hspace{2\algorithmicindent}\(f\leftarrow\) \(U[0]\)
\STATE \hspace{2\algorithmicindent}\(\Pi[f]\leftarrow\textsc{Witness}(f,\Gamma)\)
\STATE \hspace{2\algorithmicindent}\(\Gamma\leftarrow\rho(\Pi)\)
\STATE \hspace{2\algorithmicindent}\(U\leftarrow\{f\in T\setminus\operatorname{dom}(\Pi): \textsc{Witness}(f,\Gamma)\neq\bot\}\)
\STATE \textbf{if} \(\operatorname{dom}(\Pi)\neq T\): \textbf{fail}
\STATE \textbf{return} \(\Pi\)
\vspace{0.4ex}
\STATE \textbf{function} \textsc{Witness}(\(f,\Gamma\))
\STATE \textbf{for each} \(R\in\{P,C\}\):
\STATE \hspace{\algorithmicindent}
       \textbf{if} \(f\in\{R(A,B),\bar R(A,B)\}\):
\STATE \hspace{2\algorithmicindent}
       \textbf{return} \(\textsc{EdgeWitness}(f,\Gamma,R)\)
\STATE \textbf{if} \(f\in\{S(L,o),\bar S(L,o)\}\):
\STATE \hspace{\algorithmicindent}
       \textbf{return} \(\textsc{OperationWitness}(f,\Gamma)\)
\STATE \textbf{return} \(\bot\)
\end{algorithmic}
\end{algorithm}

The witness routine depends on the kind of fact $f$: succinctness and translatability facts use \Cref{alg:edge-witness}, while operation facts use \Cref{alg:operation-witness}. We write $P(A,B)$ for $B\leq A$ and $C(A,B)$ for $A\succeq B$, with $\bar P$ and $\bar C$ denoting their respective negations. We write $S(L,o)$ when $L$ supports operation $o$ and $\bar S(L,o)$ for its negation. For $R\in\{P,C\}$, define the edge set
\[
    E_R(\Gamma)=\{(A,B):R(A,B)\in\Gamma\}.
\]
We use a stable iteration order to guarantee deterministic certificate selection. For simplicity, we omit details concerning quasipolynomial bounds and citation/assumption
propagation.

We assume \textsc{BFS} implements breadth-first search, while \textsc{LemmaApplies} checks whether some lemma from \Cref{tab:operation-lemmas} or its contrapositives can certify the given fact. We let $\mathcal L$ and $\mathcal Q$ denote the
sets of languages (and classes thereof) and queries, respectively.

\begin{algorithm}[t]
\caption{Succinctness and translatability witnesses}
\label{alg:edge-witness}
\begin{algorithmic}[1]
\raggedright

\STATE \textbf{function}
       \textsc{EdgeWitness}(\(f,\Gamma,R\))

\STATE \textbf{if} \(f=R(A,B)\):
\STATE \hspace{\algorithmicindent}
       \textbf{if} \(R=P\) and \(C(A,B)\in\Gamma\):
\STATE \hspace{2\algorithmicindent}
       \textbf{return} \(\langle C(A,B)\rangle\)
\STATE \hspace{\algorithmicindent}
       \textbf{return}
       \(\textsc{PathWitness}(A,B,\Gamma,R)\)

\STATE \textbf{if} \(f=\bar R(A,B)\):
\STATE \hspace{\algorithmicindent}
       \textbf{if} \(R=C\) and \(\bar P(A,B)\in\Gamma\):
\STATE \hspace{2\algorithmicindent}
       \textbf{return} \(\langle\bar P(A,B)\rangle\)
\STATE \hspace{\algorithmicindent}
       \(w\leftarrow
       \textsc{ObstructionWitness}(A,B,\Gamma,R)\)
\STATE \hspace{\algorithmicindent}
       \textbf{if} \(w\neq\bot\): \textbf{return} \(w\)
\STATE \hspace{\algorithmicindent}
       \textbf{if} \(R=C\):
\STATE \hspace{2\algorithmicindent}
       \(U\leftarrow
       \{q\in\mathcal Q:
       \{S(B,q),\bar S(A,q)\}\subseteq\Gamma\}\)
\STATE \hspace{2\algorithmicindent}
       \textbf{if} \(U\neq\emptyset\):
\STATE \hspace{3\algorithmicindent}
       \(q\leftarrow U[0]\)
\STATE \hspace{3\algorithmicindent}
       \textbf{return}
       \(\langle S(B,q),\bar S(A,q)\rangle\)
\STATE \textbf{return} \(\bot\)

\vspace{0.4ex}

\STATE \textbf{function}
       \textsc{ObstructionWitness}(\(A,B,\Gamma,R\))
\STATE \((d_L,\textsc{ParentChain}_L)\leftarrow
       \textsc{BFS}(A,E_R(\Gamma),\mathit{backward})\)
\STATE \((d_R,\textsc{ParentChain}_R)\leftarrow
       \textsc{BFS}(B,E_R(\Gamma),\mathit{forward})\)
\STATE \(\mathcal B\leftarrow
       \{(X,Y)\in\mathcal L^2:
       \bar R(X,Y)\in\Gamma\}\)
\STATE \textbf{if} \(\mathcal B=\emptyset\):
       \textbf{return} \(\bot\)
\STATE \textbf{if}
       \(\min_{\mathcal B}\{d_L(X)+d_R(Y)\}=\infty\):
       \textbf{return} \(\bot\)
\STATE \((X,Y)\leftarrow
       \operatorname{argmin}_{\mathcal B}
       \{d_L(X)+d_R(Y)\}\)
\STATE \textbf{return}
       \(\textsc{PathWitness}(X,A,\Gamma,R)
       \mathbin{\|}\langle\bar R(X,Y)\rangle
       \mathbin{\|}\textsc{PathWitness}(B,Y,\Gamma,R)\)

\end{algorithmic}
\end{algorithm}

\begin{algorithm}[t]
\caption{Operation witnesses}
\label{alg:operation-witness}
\begin{algorithmic}[1]
\raggedright
\STATE \textbf{function} \textsc{OperationWitness}(\(f,\Gamma\))
\STATE \textbf{for each} \(q\in\mathcal Q\):
\STATE \hspace{\algorithmicindent}\textbf{if} \(f=S(L,q)\):
\STATE \hspace{2\algorithmicindent}\textbf{for each} \(K\in\mathcal L\setminus\{L\}\):
\STATE \hspace{3\algorithmicindent}\(p\leftarrow\textsc{PathWitness}(L,K,\Gamma,C)\)
\STATE \hspace{3\algorithmicindent}\textbf{if} \(S(K,q)\in\Gamma\) and \(p\neq\bot\):
\STATE \hspace{4\algorithmicindent}\textbf{return} \(p\mathbin{\|}\langle S(K,q)\rangle\)
\STATE \hspace{\algorithmicindent}\textbf{if} \(f=\bar S(L,q)\):
\STATE \hspace{2\algorithmicindent}\textbf{for each} \(K\in\mathcal L\setminus\{L\}\):
\STATE \hspace{3\algorithmicindent}\(p\leftarrow\textsc{PathWitness}(K,L,\Gamma,C)\)
\STATE \hspace{3\algorithmicindent}\textbf{if} \(\bar S(K,q)\in\Gamma\) and \(p\neq\bot\):
\STATE \hspace{4\algorithmicindent}\textbf{return} \(\langle\bar S(K,q)\rangle\mathbin{\|}p\)
\STATE \textbf{for each} lemma \(l\) in \Cref{tab:operation-lemmas}:
\STATE \hspace{\algorithmicindent}\(w\leftarrow \textsc{LemmaApplies}(l,f,\Gamma)\)
\STATE \hspace{\algorithmicindent}\textbf{if} \(w\neq\bot\): \textbf{return} \(w\)
\STATE \textbf{return} \(\bot\)
\end{algorithmic}
\end{algorithm}

\begin{algorithm}[t]
\caption{Path witnesses}
\label{alg:path-search}
\begin{algorithmic}[1]
\raggedright
\STATE \textbf{function}
       \textsc{PathWitness}(\(A,B,\Gamma,R\))
\STATE \((d,\textsc{ParentChain})\leftarrow
       \textsc{BFS}(A,E_R(\Gamma),\mathit{forward})\)
\STATE \textbf{if} \(d(B)=\infty\):
       \textbf{return} \(\bot\)
\STATE \((v_0,\ldots,v_k)\leftarrow
       \textsc{ParentChain}(A,B)\),
       where \(v_0=A\) and \(v_k=B\)
\STATE \textbf{return}
       \(\langle R(v_0,v_1),\ldots,
       R(v_{k-1},v_k)\rangle\)
\end{algorithmic}
\end{algorithm}
\section{Common-Order Simulation}\label{app:simulation}

In this section we prove \Cref{thm:commonorder}. We follow the simulation introduced by \citet{beame_2013}: at each decomposable $\land$-gate, evaluate one child first and, if it evaluates to $1$, continue to evaluate the other. This general simulation leaves open only the choice of which child to evaluate first. We construct a choice depending solely on the vtree $T$ while retaining the quasipolynomial size bound of \citet{beame2015new} to induce a variable order $\pi(T)$ on the output.

Although \Cref{thm:commonorder} demands simulation with infinite vtrees, we start with the case of finite vtrees, before explaining how to generalize to handle infinite vtrees.

We assume that an \langref{SDNNF} is represented by a triple $(C,T,\lambda)$, where $C$ is a \langref{DNNF}, $T$ is a vtree, and $\lambda$ maps each $\land$-gate to a vtree node it respects, following prior work \citep[Definition~3.7]{amarilli2020connecting}.
This definition is taken for simplicity, though it is not strictly necessary (e.g., given $(C,T)$ one may find $\lambda$ efficiently \citep[Lemma 1.6]{capelli2026habilitation}).

\begin{theorem}\label{thm:SDNNF_to_nOBDD}
For every (finite) vtree $T$ with $n$ leaves, there exists a variable order $\pi(T)$ such that, for every \langref{SDNNF} (resp. \langref{d-SDNNF}) $\mathcal D$ of size $s$ respecting $T$, there exists an equivalent \langref{nOBDD} (resp. \langref{uOBDD}) $\mathcal F$ of size $s^{O(\log n)}$ respecting $\pi(T)$.
\end{theorem}

We may assume without loss of generality that every $\land$-gate of $\mathcal D$ has exactly two children with nonempty scopes; variable-free subcircuits compute constants and can be eliminated in polynomial time. For convenience, we view each literal gate as a variable-test node with outgoing edges to a $0$-sink and a $1$-sink. For a circuit node $u$ from $\mathcal D$ we let $\mathcal D_u$ represent the subcircuit rooted at $u$ and we let $X_u$ denote the variables occurring in $\mathcal D_u$.

For every $\land$-gate $u$ of $\mathcal D$ with children $v$ and $w$, because $\mathcal D$ respects $T$, there exists some internal vtree node $t$ with children $t_1,t_2$ such that
\[
X_v\subseteq \operatorname{leaves}(T_{t_1})
\qquad\text{and}\qquad
X_w\subseteq \operatorname{leaves}(T_{t_2}).
\]
Fix one such $t(u)$ for every $\land$-gate.

\paragraph{The common order.}
For a vtree node $t$, let $W(t)=|\operatorname{leaves}(T_t)|$. If $t$ is internal, let $\operatorname{lc}(t)$ be a child of minimum weight and $\operatorname{hc}(t)$ the other child, breaking ties by choosing the left child as $\operatorname{lc}(t)$. We call these the \emph{light} and \emph{heavy} children of $t$.

This assignment induces a variable order $\pi(T)$ recursively: for a leaf $x$, set $\pi(x)=x$, and for an internal node $t$ set
\[
\pi(t)=\pi(\operatorname{lc}(t)),\pi(\operatorname{hc}(t)).
\]
Thus $\pi(T)$ is simply the leaf order of a light-first depth-first traversal of $T$. In particular, $\pi(T)$ depends only on $T$.

We can transfer this convention to $\mathcal D$. If $u$ is an $\land$-gate, call its child $v$ \emph{light} when $X_v\subseteq\operatorname{leaves}(T_{\operatorname{lc}(t(u))})$,
and call its other child \emph{heavy}. Intuitively, $u$ is split into light and heavy subcircuits in correspondence to the light and heavy subtrees of $T_{t(u)}$.

\paragraph{Stacking the children.}
We follow the construction of \citet[Definition~5.2]{beame2015new}. An $\land$-gate $u=v_\ell\land v_h$ is evaluated by first evaluating its light child $v_\ell$, and, whenever that computation reaches $1$, continuing with its heavy child $v_h$. We record the heavy children that remain to be evaluated.

For a path $P$ in $\mathcal D$ from the root to a node $u$, let
\[
e_1,\ldots,e_k
\]
be the light edges occurring on $P$, in the order in which they occur. For each $i$, let $h_i$ be the heavy sibling of the child reached by $e_i$, and define
\[
H(P)=(h_1,\ldots,h_k).
\]
Thus $H(P)$ is the ordered stack of heavy children left pending by the light edges on $P$. For every node $u$ of $\mathcal D$, let
\[
H(u)=\{H(P)\mid P\text{ is a path in }\mathcal D
\text{ from the root to }u\}.
\]
We write $\epsilon$ for the empty stack and $\sigma\cdot v$ for the stack obtained by appending $v$ to $\sigma$.

We first construct an \langref{nFBDD} with no-op nodes $\widetilde{\mathcal F}$. Its node set is
\[
V(\widetilde{\mathcal F})
=
\{(u,\sigma)\mid u\in V(\mathcal D),\ \sigma\in H(u)\},
\]
and its root is $(r,\epsilon)$, where $r$ is the root of $\mathcal D$. Its edges are of the following three types.

\begin{enumerate}
\item \textbf{Light edges.}
Let $(u,v_\ell)$ be a light edge of $\mathcal D$, and let $v_h$ be the heavy child of $u$. For every $\sigma\in H(u)$, add
\[
(u,\sigma)\longrightarrow
(v_\ell,\sigma\cdot v_h).
\]

\item \textbf{Neutral edges.}
Let $(u,v)$ be an edge of $\mathcal D$ whose source
is not an $\land$-gate.
For every $\sigma\in H(u)$, add
\[
    (u,\sigma)\longrightarrow(v,\sigma).
\]
If $u$ is a variable-test node corresponding to a literal, the new edge retains the same $0$- or $1$-label as $(u,v)$.

\item \textbf{Heavy continuations.}
Let $u$ be an $\land$-gate with light child $v_\ell$ and heavy child $v_h$. For every $\sigma\in H(u)$ and every $1$-sink $w$ reachable from $v_\ell$ in $\mathcal D$ with $\sigma \cdot v_h \in H(w)$, add
\[
(w,\sigma\cdot v_h)\longrightarrow(v_h,\sigma).
\]

\end{enumerate}

Finally, label each node $(u,\sigma)$ according to $u$. If $u$ is a variable-test node corresponding to a literal, then $(u,\sigma)$ tests the same variable.
If $u$ is an $\lor$-gate, then $(u,\sigma)$ is a nondeterministic guess node. If $u$ is a $0$-sink, then $(u,\sigma)$ is a $0$-sink. If $u$ is an $\land$-gate, then $(u,\sigma)$ is a no-op node. If $u$ is a $1$-sink, then $(u,\epsilon)$ is a $1$-sink, while $(u,\sigma)$ for $\sigma\neq\epsilon$ is a no-op node.

Let $\mathcal F$ be obtained from $\widetilde{\mathcal F}$ by contracting all no-op nodes.

\paragraph{Size and correctness.}
We first bound the size of the construction.

\begin{lemma}\label{simulation_size}
Let $L$ be the maximum number of light edges on a path in $\mathcal D$, let $M$ be the number of $\land$-gates in $\mathcal D$, and let $N$ be the total number of nodes in $\mathcal D$. Then
\[
|\mathcal F|
\leq
|\widetilde{\mathcal F}|
\leq
N(M+1)^L.
\]
\end{lemma}

\begin{proof}
Every node of $\widetilde{\mathcal F}$ has the form $(u,\sigma)$, so there are $N$ possible choices for $u$. Every entry of $\sigma$ is the heavy child of some $\land$-gate, and $|\sigma|\leq L$, since an entry is introduced only by a light edge on a path in $\mathcal D$. Hence the number of possible stacks is at most
\[
\sum_{i=0}^L M^i\leq (M+1)^L.
\]
Therefore
\[
|\widetilde{\mathcal F}|\leq N(M+1)^L.
\]
Finally, $\lvert \mathcal F\rvert \leq \lvert\widetilde{\mathcal F}\rvert$ because contracting no-op nodes cannot increase the number of nodes.
\end{proof}

Note that this construction can be performed in time polynomial in $N$, $n$, and $N(M+1)^L$, since the sets $H(u)$ can be computed by propagating distinct stacks through $\mathcal D$ in topological order, rather than enumerating all paths.

We next verify that the construction has the intended semantics.

\begin{lemma}\label{simulation_correctness}
$\mathcal F$ is an \langref{nFBDD} computing the same function as $\mathcal D$.
\end{lemma}

\begin{proof}
The stack records exactly the heavy subcircuits that remain to be evaluated. Traversing a light edge out of an $\land$-gate pushes its heavy child onto the stack. Once the light subcircuit reaches a $1$-sink, the corresponding heavy-continuation edge pops that child and begins evaluating it. Thus an $\land$-gate accepts exactly when both of its children accept. Neutral edges preserve the behavior of $\lor$-gates and literal tests. It follows inductively that $\widetilde{\mathcal F}$, and hence $\mathcal F$, computes the same function as $\mathcal D$.

It remains to verify the read-once property. Whenever a heavy-continuation edge moves from the completed light subcircuit of an $\land$-gate to its heavy child, decomposability gives
\[
X_{v_\ell}\cap X_{v_h}=\emptyset.
\]
Thus no variable tested while evaluating the light child can be tested while evaluating its heavy sibling. Applying this argument recursively to the nested subcircuits represented by the stack shows that no source-to-sink path of $\mathcal F$ tests any variable more than once. Since every internal node of $\mathcal F$ is either a variable-test node or a nondeterministic guess node, $\mathcal F$ is an \langref{nFBDD}.
\end{proof}

\Cref{simulation_size} and \Cref{simulation_correctness} actually generalize to any choice of light and heavy edges. The next proposition demonstrates the advantage of our choice. The crucial point is that the number of light edges on any path is logarithmic in the number of leaves of $T$.

\begin{proposition}\label{simulation_depth_bound}
Every root-to-leaf path of $\mathcal D$ contains at most $\log_2 n$ light edges.
\end{proposition}

\begin{proof}
If there are no light edges, there is nothing to prove. Otherwise, let
\[
g_1,\ldots,g_L
\]
be the $\land$-gates whose light edges occur, in order, on some root-to-leaf path of $\mathcal D$, and let $t_i=t(g_i)$.

After the light edge out of $g_i$ is taken, the remainder of the path lies in the subcircuit rooted at the light child of $g_i$. Hence, for $i<L$, both children of $g_{i+1}$ use variables contained in
\[
\operatorname{leaves}(T_{\operatorname{lc}(t_i)}).
\]
Since both children have nonempty scopes, the vtree node $t_{i+1}$ witnessing the decomposition at $g_{i+1}$ must lie in the subtree rooted at $\operatorname{lc}(t_i)$. Consequently,
\[
W(t_{i+1})
\leq
W(\operatorname{lc}(t_i))
\leq
\frac{W(t_i)}{2}.
\]
Iterating gives
\[
W(t_L)
\leq
\frac{W(t_1)}{2^{L-1}}
\leq
\frac{n}{2^{L-1}}.
\]
Because $g_L$ has two children with nonempty scopes over disjoint sides of $t_L$, we have $W(t_L)\geq 2$. Therefore
\[
2\leq\frac{n}{2^{L-1}},
\]
and hence
\[
L\leq\log_2 n.\qedhere
\]
\end{proof}

Combining \Cref{simulation_size,simulation_depth_bound}, and using $M,N\leq s$, we obtain
\[
|\mathcal F|
\leq
N(M+1)^L
\leq
s(s+1)^{\log_2 n}
=
s^{O(\log n)}.
\]

It remains to show that $\mathcal F$ respects the order $\pi(T)$.

\begin{lemma}\label{simulation_follows_pi_t}
$\mathcal F$ respects $\pi(T)$.
\end{lemma}

\begin{proof}
Consider a source-to-sink path of $\mathcal F$. The construction evaluates every $\land$-gate by completely evaluating its light child before beginning its heavy child. If $u$ is an $\land$-gate and $t=t(u)$, then by definition of $\pi(T)$ every variable in
\[
\operatorname{leaves}(T_{\operatorname{lc}(t)})
\]
precedes every variable in
\[
\operatorname{leaves}(T_{\operatorname{hc}(t)}).
\]
Hence every variable that can be tested while evaluating the light child of $u$ precedes every variable that can be tested while evaluating its heavy child.

The same statement applies recursively within each child. Therefore the sequence of variable tests produced by the light-first evaluation of $\mathcal D$ agrees with the recursive light-first order defining $\pi(T)$. Every source-to-sink path of $\mathcal F$ consequently tests variables in the order $\pi(T)$.
\end{proof}

By \Cref{simulation_correctness,simulation_follows_pi_t}, $\mathcal F$ is therefore an \langref{nOBDD} respecting $\pi(T)$.

We finally consider the deterministic case.

\begin{lemma}\label{simulation_determinism}
If $\mathcal D$ is deterministic, then $\mathcal F$ is an \langref{uOBDD}.
\end{lemma}

\begin{proof}
Suppose that $\mathcal D$ is deterministic. The only nondeterministic choices in $\mathcal F$ arise from copies of $\lor$-gates of $\mathcal D$. For any assignment, at most one child of such a gate can evaluate to $1$. The light-edge and heavy-continuation edges introduce no additional choices. Thus every assignment has at most one accepting path in $\mathcal F$, so $\mathcal F$ is unambiguous. Together with \Cref{simulation_follows_pi_t}, this makes $\mathcal F$ an \langref{uOBDD}.
\end{proof}

We have now proved \Cref{thm:SDNNF_to_nOBDD}. The order $\pi(T)$ is determined solely by $T$, and \Cref{simulation_depth_bound,simulation_size} give the size bound $s^{O(\log n)}$ for $n\geq 2$.
Moreover, the construction takes time polynomial in $n$ and $s^{O(\log n)}$.
Note also that $s\ge n$ since the representation $(C,T,\lambda)$ has size at least $n$. Thus $s^{O(\log n)}\le s^{O(\log s)}$.

However, this is not quite sufficient to establish \Cref{thm:commonorder}, because we have no guarantee that for two vtrees $T_m$, $T_n$ in the infinite vtree, we will obtain compatible orders $\pi(T_m)$, $\pi(T_n)$.

\begin{figure}[t]
    \centering
    \begin{tikzpicture}[
        internal/.style={
            circle, fill, inner sep=1.5pt
        },
        leaf/.style={inner sep=1pt},
        light/.style={dashed, thick},
        heavy/.style={solid, thick},
        x=1cm, y=1cm
    ]

    \begin{scope}
        \node at (0,0.4) {$T_3$};

        \node[internal] (r3) at (0,0) {};
        \node[leaf] (x13) at (-0.7,-0.65) {$x_1$};
        \node[internal] (b3) at (0.7,-0.65) {};
        \node[leaf] (x23) at (0.3,-1.3) {$x_2$};
        \node[leaf] (x33) at (1.1,-1.3) {$x_3$};

        \draw[light] (r3) -- (x13);
        \draw[heavy] (r3) -- (b3);
        \draw[light] (b3) -- (x23);
        \draw[heavy] (b3) -- (x33);
    \end{scope}

    \begin{scope}[xshift=3.8cm]
        \node at (0,0.4) {$T_5$};

        \node[internal] (r5) at (0,0) {};
        \node[internal] (a5) at (-0.9,-0.65) {};
        \node[internal] (b5) at (0.9,-0.65) {};
        \node[internal] (c5) at (-1.35,-1.3) {};

        \node[leaf] (x15) at (-1.75,-1.95) {$x_1$};
        \node[leaf] (x45) at (-0.95,-1.95) {$x_4$};
        \node[leaf] (x55) at (-0.45,-1.3) {$x_5$};
        \node[leaf] (x25) at (0.5,-1.3) {$x_2$};
        \node[leaf] (x35) at (1.3,-1.3) {$x_3$};

        \draw[heavy] (r5) -- (a5);
        \draw[light] (r5) -- (b5);
        \draw[heavy] (a5) -- (c5);
        \draw[light] (a5) -- (x55);
        \draw[light] (c5) -- (x15);
        \draw[heavy] (c5) -- (x45);
        \draw[light] (b5) -- (x25);
        \draw[heavy] (b5) -- (x35);
    \end{scope}

    \end{tikzpicture}
    \caption{Two compatible vtrees whose light-first
    traversals induce incompatible variable orders.
    Dashed edges denote light edges.}
    \label{fig:incompatible-light-first}
\end{figure}
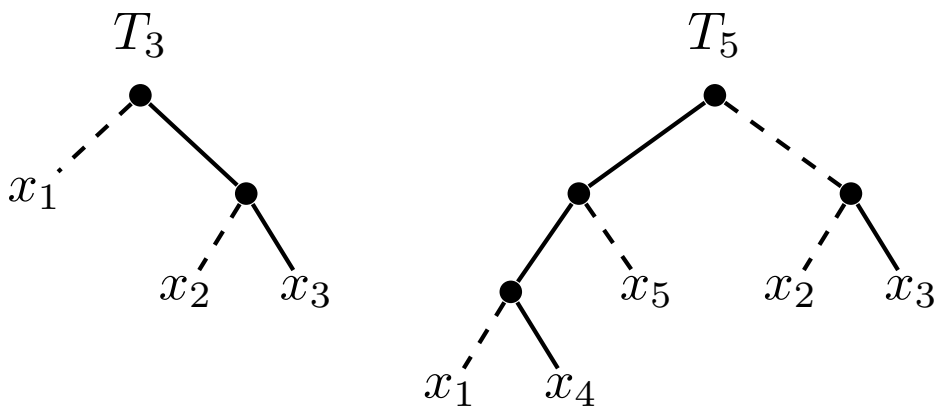

\paragraph{Compatible variable orders.}

For the simulation of \Cref{app:simulation} to return compatible orders, we need the choices of light and heavy children to be compatible among the vtrees. In particular, assignments of light/heavy to the edges of $T_n$ and $T_m$ should yield orders $\pi(T_n)$ and $\pi(T_m)$ that are compatible, assuming compatibility of $T_n$ and $T_m$. We also need to ensure that any path has only logarithmically many light edges. These two goals are in tension, but we show can both be achieved.
With only two vtrees $T_n$ and $T_{n+k}$ the solution is simple: use the choices of light and heavy from $T_{n+k}$. Both functions can be thought of as functions on $[n+k]$ and simulation can be performed without issue. Unfortunately, with an \emph{infinite} vtree, this fails.

However, we show that there is still a choice of light and heavy edges to each vtree $T_n$ in a family $T=(T_n)_{n\in\mathbb{N}}$ such that the resulting orders $\pi(T_n)$ and $\pi(T_m)$ for $n\neq m$ remain compatible. The idea is to assign the light and heavy edges in stages.
To assign the edges of stage $k+1$, we first retain all of the light-heavy assignments from stage $k$, then use our leaf-counting approach from \Cref{thm:SDNNF_to_nOBDD}.

Of course, the assignments from the earlier stage may be quite poor in the sense that they may produce long chains of light edges. However, if the number of edges assigned in stage $k+1$ is much larger than that of stage $k$, this effect is outweighed. We formalize this below.

\begin{lemma}\label{lem:compatible-assignment}
For any infinite vtree $T=(T_n)_{n\in\mathbb{N}}$, there exists a choice of light and heavy children in the $T_n$ such that every root-to-leaf path in $T_n$ contains $O(\log n)$ light edges.
\end{lemma}

\begin{proof}
Let $N_k = 2^{2^k}$ for $k \geq 0$.

We consider $T_{N_k}$ at each stage $k$ inductively. For every previously assigned internal node in the stages up to $k-1$, we keep the assignment as is. For unassigned internal nodes, we choose as light the child with fewer leaves, breaking ties in favor of the left child.

Consider any root-to-leaf path $p$ in $T_n$, and let $k$ be the smallest $k$ such that $n\leq N_k$.

For each stage $j\leq k$, consider the light edges on $p$ whose assignments were made at stage $j$. By compatibility of the vtrees, their corresponding nodes and branches lie along a single root-to-leaf path in $T_{N_j}$. At each such edge, the number of leaves decreases by at least a factor of two in $T_{N_j}$, so there are at most $\log_2 N_j$ such edges.

This implies that the total number of light edges
is at most
\[
    \sum_{j=0}^k \log_2 N_j
    = \sum_{j=0}^k 2^j
    = 2^{k+1}-1
    < 2\log_2 N_k.
\]
By minimality of $k$, for $k>0$ we have
$N_{k-1}<n$, and hence
$N_k=N_{k-1}^2<n^2$.
Thus, the total number of light edges is at most
$4\log_2 n=O(\log n)$.
For $k=0$ and $n=2$, there is at most one light edge.
For $n=1$, there are no edges.
\end{proof}

Since the assignments are preserved across stages, the light-first traversals induce compatible variable orders on the $[n]$, and hence a total variable order $\pi(T)$ on $\mathbb{N}$. This preserves the quasipolynomial size bound while ensuring that the output respects $\pi(T)$, rather than just an order determined by $T_n$.

If the input \langref{SDNNF} $(C,T_{n},\lambda)$ has size $s$, then by compatibility, $C$ respects $T_{N_k}$ for the smallest $N_k\geq n$. For $n\geq 2$, we have that $n \leq N_k \leq n^2$.
Since $N_k \leq s^2$ and the number of light edges on any circuit path is $O(\log N_k)$, the constructed diagram has size $s^{O(\log s)}$. This establishes \Cref{thm:commonorder}.

\paragraph{Translatability.}
We remark at this point that for suitable vtree families, the simulation is efficiently computable.

We say a vtree family $T=(T_n)_{\mathbb{N}}$ is \emph{uniform} if there exists a polynomial-time Turing machine mapping $1^n$ to $T_n$. Observe that for uniform vtree families, the above translation may be performed in quasipolynomial time.
In particular, in the proof of \Cref{lem:compatible-assignment}, after obtaining $T_{N_k}$, all preceding stage vtrees can be reconstructed by restriction, and hence the assignments can be computed in polynomial time.

\section{\langref{cSDD} versus \langref{FBDD}}\label{app:csdd-fbdd}

\subsection{Sentential Decision Diagrams}
We recall the definitions of sentential decision diagrams from \citet{darwiche2011sdd}.

\begin{definition}[\langref{SDD}]
Let $T$ be a vtree over a set of variables $X$. An \langref{SDD} respecting $T$ is defined recursively as follows.
\begin{itemize}
    \item A Boolean constant is an \langref{SDD} respecting any vtree.
    \item A literal $x$ or $\lnot x$ is an \langref{SDD} respecting the leaf labeled $x$.
    \item Let $t$ be an internal node of $T$, with children $t_\ell$ and $t_r$. Then a sentential decision respecting $t$ is an expression of the form
    \[
        \bigvee_{i=1}^k(p_i\land s_i),
    \]
    where each $p_i$ is an \langref{SDD} respecting a subtree of $T_{t_\ell}$, and each $s_i$ is an \langref{SDD} respecting a subtree of $T_{t_r}$.
    Moreover, the $p_i$ satisfy
    \begin{align*}
        p_i &\not\equiv 0
            &&\text{for every }i,\\
        p_i\land p_j &\equiv 0
            &&\text{for }i\neq j,\\
        \bigvee_{i=1}^k p_i &\equiv 1.
    \end{align*}
\end{itemize}
An \langref{SDD} is said to respect $T$ if it respects some node of $T$. For each decision, the $p_i$ and $s_i$ are referred to as \emph{primes} and \emph{subs}, respectively.
\end{definition}

This implies that the satisfying assignments of primes partition the assignments to the variables of the left subtree. An \langref{SDD} may share subdiagrams, yielding a directed acyclic graph. Its \emph{size} is the total number of prime-sub pairs over its distinct sentential decisions.

\begin{definition}[Compressed \langref{SDD}]
An \langref{SDD} is \emph{compressed} if every sentential decision in it satisfies
\[
    s_i\not\equiv s_j\qquad \forall i \neq j.
\]
Denote the language of compressed \langref{SDD}{s} by \langref{cSDD}.
\end{definition}

Together with trimming, compression gives a canonical representation for a fixed vtree \citep{darwiche2011sdd}.

Also, a vtree is called \emph{right-linear} if the left child of every internal node is a leaf. Each such vtree corresponds to the variable order induced by a left-to-right leaf traversal.

In particular, every decision node of an \langref{OBDD} can be viewed as a sentential decision, with the primes $x$ and $\lnot x$. A reduced \langref{OBDD} respecting an order $\pi$ is therefore a \langref{cSDD} respecting the right-linear vtree corresponding to $\pi$.

\subsection{Proof of \Cref{thm:csdd-fbdd}}

\begin{proof}

By Bertrand's postulate, $p=O(n)$.

Recall that the weighted sum function is
\[
WS_n(x)=
\begin{cases}
x_{S(x)} & \text{if } S(x)\in[n],\\
x_1 & \text{otherwise}.
\end{cases}
\]
\citet{savicky1996large} proved that $\text{WS}_n$ has \langref{FBDD} size $2^{\Omega(n)}$.

For $i\in[n]$ and $b\in\{0,1\}$, define
\[
P_i^b(x)=(S(x)=i)\land(x_i=b).
\]
Also define
\[
P_*^b(x)=(S(x)\notin[n])\land(x_1=b)
\]
for $b\in\{0,1\}$.

These predicates are mutually exclusive. They are also exhaustive: for every input $x$, either $S(x)=i$ for some $i\in[n]$, or $S(x)\notin[n]$. In either case, exactly one of the two predicates corresponding to $b=0$ and $b=1$ is true. Thus, after omitting any empty predicates, they form a partition of $\{0,1\}^n$.

Choose a vtree whose root separates the $x$ variables from the $y$ variables. Let the subtree for the $x$ variables be right-linear in the order
\[
x_1,\ldots,x_n.
\]
At the root, use the decision
\[
\bigvee_{\substack{i\in[n],\,b\in\{0,1\}\\P_i^b\text{ is nonempty}}}
(P_i^b(x)\land y_i^b)
\lor
\bigvee_{\substack{b\in\{0,1\}\\P_*^b\text{ is nonempty}}}
(P_*^b(x)\land y_*^b).
\]
The primes form a partition, and the subs are distinct variables.
Therefore, the root decision is compressed.

We next construct \langref{OBDD}{s} for the primes. To compute $S(x)=i$, read
$x_1,\ldots,x_n$ in order and keep track of the running sum modulo
$p$. This requires at most $p$ states at each of the $n$ levels, so
the \langref{OBDD} has size $O(np)$.

The condition $x_i=b$ can be checked when $x_i$ is read. If its value
is not $b$, the computation immediately goes to the false sink.
Therefore, adding the condition $x_i=b$ does not require an extra
factor in the size. The same argument applies to $x_1=b$.

The condition $S(x)\notin[n]$ is handled by the same running-sum
\langref{OBDD}, with a different set of accepting states. Hence, every prime
has an \langref{OBDD} of size
\[
O(np)=O(n^2).
\]

Viewing these reduced \langref{OBDD}{s} as \langref{cSDD}{s} respecting the right-linear vtree on $x_1,\ldots,x_n$, we obtain a compressed sentential decision at the root. Since there are at most $2n+2$ primes, the total size of the \langref{cSDD} is $O(n^3)$.

For the lower bound, restrict the selector variables by setting
\[
y_i^0=0,\qquad y_i^1=1
\]
for every $i\in[n]$, and
\[
y_*^0=0,\qquad y_*^1=1.
\]
For any input $x$, exactly one prime is true. If $S(x)=i\in[n]$, the restricted function outputs $x_i$. If $S(x)\notin[n]$, it outputs $x_1$. Thus, the restricted function is exactly $WS_n$.

Restricting variables cannot increase the size of the smallest \langref{FBDD}. Therefore,
\[
\langref{FBDD}(GWS_n)
\geq \langref{FBDD}(WS_n)
=2^{\Omega(n)}.
\]

Note that $GWS_n$ has $n+(2n+2)=3n+2$ variables. Thus, the lower bound is also exponential in the total number of variables of $GWS_n$.

Finally, the vtrees used in the construction can be chosen to belong to a single infinite vtree. To see this, enumerate the variables as
\[
    y_*^0, y_*^1,
    x_1, y_1^0, y_1^1,
    x_2, y_2^0,y_2^1, \ldots.
\]
For each $n\geq 1$, let $T_{3n+2}$ be the vtree whose root separates the $x$ and $y$ variables. On each side, use a right-linear vtree respecting the order induced by the enumeration above. This provides mutually compatible vtrees, since restricting $T_{3(n+1)+2}$ to the first $3n+2$ variables yields $T_{3n+2}$. The remaining finite vtrees may be obtained by restriction to yield the infinite vtree $T$. Consequently, $\langref{FBDD} \not \leq_q \langfam{cSDD}{T}$.
\end{proof}

\section{Lower Bounds}

\subsection{Proof of \Cref{thm:vtree}}\label{app:vtree}

We first prove the following simple proposition which will also be used later.

\begin{proposition}\label{prop:balanced-vtree-node}
For any vtree $T$ with $n \geq 2$ leaves, there is a node $v$ in $T$ such that the partition induced by $v$ is balanced.
\end{proposition}

\begin{proof}[Proof of \Cref{prop:balanced-vtree-node}]
To find such a $v$, begin at the root, and repeatedly move to the child containing more leaves, while the current node contains more than $2n/3$ leaves. Let $v$ be the first node reached with at most $2n/3$ leaves. Since its parent contains more than $2n/3$ leaves and $v$ is the larger child, $v$ contains more than $n/3$ leaves. Thus, both parts of the partition induced by $v$ contain at least $n/3$ variables.
\end{proof}

\begin{proof}[Proof of \Cref{thm:vtree}]
Fix a set $X$ of $n$ Boolean variables and any vtree $T$ over $X$. By \cref{prop:balanced-vtree-node}, there exists a vertex $v$ of $T$ such that the partition $\Pi=(\Pi_0,\Pi_1)$ induced by $v$ satisfies $|\Pi_b|\ge n/3$ for $b=0,1$.  Now for $b=0,1$ let $\Pi_b'\subseteq \Pi_b$ be arbitrary such that $|\Pi_b'|=\lceil n/3 \rceil$, and fix some bijection $\iota:\Pi_0'\to\Pi_1'$.

Define $f:\{0,1\}^{X}\to \{0,1\}$ to be given by $f(x)=1$ iff for all $i\in \Pi_0'$, $x(i)=x(\iota(i))$. Intuitively, $f$ is checking equality of $x|_{\Pi_0'}$ and $x|_{\Pi_1'}$ up to the bijection $\iota$.

We now use the \emph{fooling set technique} to show that any cover of $f^{-1}(1)$ by $\Pi$-rectangles contains at least $2^{n/3}$ rectangles. Let $F$ be the set of all $x\in \{0,1\}^X$ formed by setting $x(i)\in\{0,1\}$ arbitrarily for $i\in \Pi_0'$, setting $x(\iota(i))=x(i)$, and setting $x(j)=0$ for $j\not\in \Pi_0'\cup\Pi_1'$. Observe that $f(x)=1$ for all $x\in F$, but for any distinct $x, y\in F$, the assignment $z$ formed by taking the $\Pi_0$ part of $x$ and the $\Pi_1$ part of $y$ satisfies $f(z)=0$ (since the $\Pi_0'$ and $\Pi_1'$ parts of $z$ come from $x$ and $y$ respectively, but $x\neq y$). Thus, no two distinct members of $F$ can reside in the same $1$-monochromatic $\Pi$-rectangle. And so, by \Cref{thm:cc},
\[
\langfam{SDNNF}{T}(f)\ge C_1^\Pi(f)\ge |F|\ge 2^{n/3}.
\]
It is easy to check that $f$ is computable by an \langref{OBDD} of size $O(n)$ with respect to any variable order that interleaves the variables of $\Pi_0'$ and $\Pi_1'$ in the sense that $i\in \Pi_0'$ is followed by $\iota(i)\in \Pi_1'$.
\end{proof}

\subsection{Proof of \Cref{thm:conjunction-is-hard}}
\label{app:conjunction}

Recall the indicator function $\text{PERM}_n$ for permutation matrices. An input $x\in\{0,1\}^{n^2}$ is interpreted as an $n\times n$ matrix, and $\text{PERM}_n(x)=1$ if and only if each row and column of $x$ contains exactly one $1$.

\begin{proof}[Proof of \Cref{thm:conjunction-is-hard}]
Let $X$ be a set of $n^2$ Boolean variables interpreted as an $n\times n$ matrix. Let
$f,g:\{0,1\}^X\to\{0,1\}$ be given by $f(x)=1$ iff every row of $x$ contains exactly one $1$, and $g(x)=1$ iff every column of $x$ contains exactly one $1$.

An \langref{OBDD} for $f$ can be constructed by reading the variables in row-by-row order and keeping track of whether zero, one, or more than one $1$ has been seen
in the current row. The computation rejects whenever a row does not contain exactly one $1$, and otherwise proceeds to the next row. This requires only a constant number of nodes per variable, yielding size $O(n^2)$. By symmetry, $g$ admits an \langref{OBDD} of size $O(n^2)$ in column-by-column order.

Finally, observe that $f\land g=\text{PERM}_n$, which is known to have \langref{DNNF} size $2^{\Omega(n)}$
\citep{de2020lower}.
\end{proof}

\subsection{Proof of Theorem \ref{thm:disjunction-is-hard-SDNNF}}\label{app:disjunction}

To prove Theorem \ref{thm:disjunction-is-hard-SDNNF}, we first need a simple proposition about balanced partitions of matrices. For $X$ a set of $n^2$ Boolean variables interpreted as an $n$-by-$n$ matrix, and $\Pi=(\Pi_0,\Pi_1)$ a partition of $X$, we say a row (resp. column) of $X$ is \emph{mixed} (with respect to $\Pi$) if it contains variables from both $\Pi_0$ and $\Pi_1$.

\begin{proposition}\label{prop:mixed-rows}
If $\Pi$ is balanced, then there are at least $n/6$ mixed rows or at least $n/6$ mixed columns.
\end{proposition}

\begin{proof}[Proof of Proposition \ref{prop:mixed-rows}]
Let $r$ denote the number of mixed rows, and $c$ the number of mixed columns. Suppose for contradiction that $r<n/6$ and $c<n/6$.

This implies that there is at least one nonmixed row and at least one nonmixed column. Since every row intersects every column, all nonmixed rows and columns must lie in the same part of $\Pi$. Call this part $\Pi_b$.

As a result, every variable in $\Pi_{1-b}$ lies in a mixed row or mixed column. Hence,
\[
    |\Pi_{1-b}| \leq n(r+c)<n^2/3,
\]
contradicting the balancedness of $\Pi$. Thus, either $r\geq n/6$, or $c\geq n/6$.
\end{proof}

\begin{proof}[Proof of Theorem \ref{thm:disjunction-is-hard-SDNNF}]
Using a row-by-row and column-by-column variable order for $\MR_n$ and $\MC_n$ respectively, it is easy to construct the small \langref{OBDD}{s}.
Consider an \langref{SDNNF} computing $\MR_n\lor \MC_n$ respecting vtree $T$.
By Proposition \ref{prop:balanced-vtree-node}, there is a node $v$ in $T$ inducing a balanced partition $\Pi$ of $X$.
By Proposition \ref{prop:mixed-rows} and symmetry, we may assume there are at least $n/6$ mixed rows under $\Pi$.
By Theorem \ref{thm:cc}, it now suffices to show $C_1^\Pi(\MR_n\lor \MC_n)\ge 2^{\Omega(n)}$. We construct a fooling set.

First, distinguish two rows of $X$ arbitrarily.
Now let $F$ be the set of all $x\in \{0,1\}^X$ formed as follows. For the two distinguished rows, set the first to all $0$s and the other to all $1$s. For each other nonmixed row, set all variables to $0$. For each other mixed row, pick an arbitrary $b\in \{0,1\}$ and set all variables in the row to $b$.
Now observe that $(\MR_n\lor \MC_n)(x)=1$ for all $x\in F$. On the other hand, for any $x\neq y\in F$, we now claim that the assignment $z$ formed by taking the $\Pi_0$ part of $x$ and the $\Pi_1$ part of $y$ satisfies $(\MR_n\lor \MC_n)(z)=0$. See this as follows. First, $x\neq y$ means there is some mixed row where $x$ and $y$ differ, but then $z$ is not monochromatic in that row. On the other hand, $z$ is not monochromatic in any column either since the two distinguished rows are respectively all $0$ and all $1$ in every member of $F$. The lower bound follows since $|F|\ge 2^{\frac{n}{6}-2}\ge 2^{\Omega(n)}$.
\end{proof}

\subsection{Existential quantification}
\label{app:existential-quantification}

We use a standard observation to conclude intractability of existential quantification from intractability of bounded disjunction \citep{darwiche2002knowledge,vinall2024structured}.

\begin{proposition}\label{prop:existential}
Let $\langref{A}$ be a representation language such that $\langref{A}$ is not tractable for bounded disjunction. Suppose that given any $\langref{A}$-representations $f$ and $g$, an $\langref{A}$-representation of the function $(x\land f)\lor(\lnot x\land g)$, where $x$ is a fresh variable, may be computed in time polynomial in $|f|+|g|$. Then, $\langref{A}$ is not tractable for singleton existential quantification.
\end{proposition}

\begin{proof}
Observe that
\[
    \exists x.\big((x\land f)\lor(\lnot x\land g)\big)
    \equiv f\lor g.
\]
Thus, efficient singleton existential quantification would imply efficient bounded disjunction.
\end{proof}

We obtain the following corollary.

\begin{corollary}\label{cor:existential-quanitfication}
The following representation languages and classes are not tractable for singleton forgetting: \langref{d-DNNF}, \langref{dec-DNNF}, \langref{uFBDD},
\langfam{d-SDNNF}{T}, \langfam{dec-SDNNF}{T}, and \langfam{uOBDD}{<}.
\end{corollary}

Recall that a class of representation languages is tractable for a transformation only if every language in the class is tractable for that transformation. Thus, finding a single vtree or variable order for which existential quantification is intractable suffices for each class-level claim.

\begin{proof}
For \langref{d-DNNF}, \langref{dec-DNNF}, and \langref{uFBDD}, the result follows from
\Cref{prop:existential} and \Cref{thm:disjunction-is-hard-d-DNNF}, since in each of these languages one may efficiently construct a decision on a fresh variable whose two
branches are the given representations.

For \langfam{d-SDNNF}{T} and \langfam{uOBDD}{<}, we use the construction in \citet[Appendix A, proof of Theorem 5]{vinall2024structured}. In particular, there exist pairs of functions $f$ and $g$ admitting unambiguous \langref{DNF}{s} of size at most $s$ whose disjunction requires superpolynomial \langref{d-SDNNF} size in $s$.

Observe that an unambiguous \langref{DNF} can be translated into a polynomial-size \langref{uOBDD} respecting any variable order, by nondeterministically choosing a term and testing its literals in the given order. Similarly, it can be translated into a polynomial-size \langref{d-SDNNF} respecting any vtree, by representing each term as a conjunction respecting the vtree.

Fix the variable order $y<x_1<x_2<\cdots$ and let $T$ be the corresponding right-linear infinite vtree.

By renaming variables, we may assume that $f$ and $g$ use only variables in $\{x_1,\ldots,x_m\}$ for some $m=O(s)$, and that $y$ is fresh.
\[
    h=(y\land f)\lor(\lnot y\land g)
\]
admits representations of size polynomial in $s$ in both \langfam{uOBDD}{<} and \langfam{d-SDNNF}{T}, including their finite structure encodings.
However, $\exists y.h\equiv f\lor g$ requires superpolynomial \langref{d-SDNNF} size, and hence superpolynomial \langref{uOBDD} size as well.

Finally, for \langfam{dec-SDNNF}{T}, let $T'$ be the balanced vtree on four variables with root partition $\{x_1,x_2\}\mid\{x_3,x_4\}$.
Consider the functions
\[
    f=x_1\lor x_2,\qquad g=x_3\lor x_4.
\]
Both admit \langref{dec-SDNNF} representations respecting $T'$, but we will show that $f\lor g$ does not.

Suppose otherwise, and consider the smallest \langref{dec-SDNNF} respecting $T'$ and computing $f\lor g$.

Since $f \lor g$ depends on all four variables, its root must be either a conjunction gate or a decision gate.

If the root is a conjunction, no child can compute a constant function, since otherwise the conjunction could be replaced by one of its children. By structured decomposability, the children must then respect the root partition of $T'$.

However, $f \lor g= x_1\lor x_2 \lor x_3 \lor x_4$ does not factor as a conjunction across the root partition of $T'$.

On the other hand, setting any decision variable to zero yields a cofactor depending on the three remaining variables, and no node in $T'$ separates a single variable from all three remaining variables.

Thus, $f \lor g$ has no \langfam{dec-SDNNF}{T'} representation.

Extend $T'$ by adding a new root with children $x_5$ and the root of $T'$, and extend the resulting finite vtree to an infinite vtree $T$. Then the function
\[
    h=(x_5\land f)\lor(\lnot x_5\land g)
\]
admits a \langref{dec-SDNNF} respecting $T$, whereas $\exists x_5.h\equiv f\lor g$ does not. Indeed, any such representation, after conditioning on all variables other than $x_1,\ldots,x_4$ and simplifying the resulting constant gates, would yield a \langref{dec-SDNNF} respecting $T'$. Thus, \langfam{dec-SDNNF}{T} is not even closed
under singleton existential quantification.
\end{proof}

\section{Other Transformations}\label{app:other}
We generalize some arguments from the proof of \citet[Proposition 5.1]{darwiche2002knowledge} to show the following results.

\subsection{Unbounded Conjunction}
\begin{theorem} \label{thm:unbounded-conjunctions}
Let $A$ be a representation language such that any clause $C$ containing $n$ variables can be converted into an equivalent representation in $A$ in time polynomial in $n$. Suppose also that \langref{CNF} cannot be translated in polynomial time to $A$. Then $A$ cannot support polynomial-time unbounded conjunction.
\end{theorem}
\begin{proof}
    If $A$ supported unbounded conjunction, then any \langref{CNF} formula could be compiled into $A$ in polynomial time by converting every clause into $A$ and then conjoining them.
\end{proof}

\begin{corollary}
    The following representation languages are not tractable for unbounded conjunction: \langref{cSDD}, \langref{d-SDNNF}, \langref{DNNF}, \langref{FBDD}, \langref{nFBDD}, \langref{nOBDD}, \langref{SDD}, \langref{SDNNF}, \langref{uFBDD}, \langref{uOBDD}, \langref{OBDD}, \langref{TDD}, \langref{dec-DNNF}, and \langref{dec-SDNNF}.
\end{corollary}

\subsection{Unbounded Disjunction}

As a dual to \Cref{thm:unbounded-conjunctions} we obtain the following result.
\begin{theorem} \label{thm:unbounded-disjunctions}
Let $A$ be a representation language such that any term $T$ containing $n$ variables can be converted into an equivalent representation in $A$ in time polynomial in $n$. Suppose also that \langref{DNF} cannot be translated in polynomial time to $A$. Then $A$ cannot support polynomial-time unbounded disjunction.
\end{theorem}
\begin{proof}
    If $A$ supported unbounded disjunction, then any \langref{DNF} formula could be compiled into $A$ in polynomial time by converting every term into $A$ and then disjoining them.
\end{proof}
\begin{corollary}
    The following representation language classes are not tractable for unbounded disjunction: \langfam{d-SDNNF}{T}, \langfam{OBDD}{<}, \langfam{SDD}{T}, \langfam{dec-SDNNF}{T}, \langfam{cSDD}{T}, \langfam{TDD}{T}, and \langfam{uOBDD}{<}.
\end{corollary}

\subsection{Forgetting}
We present another adaptation of an argument from \citet{darwiche2002knowledge} that requires more careful reasoning.
\begin{theorem} \label{thm:forgetting}
   Let $\mathcal L$ be a class of representation languages satisfying $\mathcal L \leq \langfam{OBDD}{<}$. Suppose there exists some family $\mathcal D$ of \langref{DNF}{s} over a fixed infinite set of data variables such that, for each $\langref{L}\in\mathcal L$, there is no polynomial bound on the size of equivalent $\langref{L}$-representations in terms of the sizes of the \langref{DNF}{s} in $\mathcal D$. Assuming infinitely many other variables are available, then $\mathcal L$ is not tractable for forgetting.
\end{theorem}
\begin{proof}

Fix a total order $\pi'$ in which the reserved selector variables $v_1, v_2, \ldots$, in that order, precede all data variables. Let $\pi$ be its restriction to the data variables.

Let $\Gamma=\bigvee_{i=1}^n \gamma_i$ be any \langref{DNF} in $\mathcal D$. Construct an \langfam{OBDD}{\pi} $A_i$ for each $\gamma_i$ using the data variables. Using selector variables $\{v_1, ..., v_{n-1}\}$, define:
\[
B_n=A_n,\qquad B_i = (v_i \wedge A_i) \vee (\neg v_i \wedge B_{i+1})
\].
As illustrated in \Cref{fig:selector-obdd}, $B_1$ respects $\pi'$ and satisfies $\exists\{v_1,\ldots,v_{n-1 }\}.B_1\equiv\Gamma$.

All resulting \langref{OBDD}{s} respect the same fixed order $\pi'$, and have size polynomial in the size of their corresponding \langref{DNF}, including their finite order encodings. By assumption, there exists a single $L\in\mathcal L$ in which these \langref{OBDD}{s} have equivalent representations of polynomial size.

However, if $\mathcal L$ were tractable for forgetting, then forgetting the selector variables would yield polynomial-size $L$-representations of the \langref{DNF}{s} in $\mathcal D$, which contradicts our hypothesis.

\end{proof}

For each target in the following corollary, the required \langref{DNF} size lower bounds hold for the corresponding unrestricted languages; renaming the hard \langref{DNF} families to the data variables preserves the lower bounds.

\begin{corollary}
    The following representation languages and classes are not tractable for forgetting: \langref{dec-SDNNF}, \langref{SDD}, \langfam{SDD}{T}, \langref{cSDD}, \langfam{cSDD}{T}, \langref{TDD}, and \langfam{TDD}{T}.
\end{corollary}

\begin{figure}[t]
\centering
\begin{tikzpicture}[
    x=1cm,
    y=1cm,
    selector/.style={
        circle,
        draw,
        minimum size=6.5mm,
        inner sep=0pt
    },
    term/.style={
        draw,
        rounded corners,
        minimum width=14mm,
        minimum height=7mm,
        align=center
    },
    edge/.style={
        ->,
        >=stealth,
        semithick
    },
    every node/.style={font=\small}
]
\node[selector,label=above:{$B_1$}] (v1) at (0,0)
    {$v_1$};
\node[selector] (v2) at (0,-1.1)
    {$v_2$};
\node[selector] (vn) at (0,-3.3)
    {$v_{n-1}$};

\node[term] (a1) at (2.0,0)
    {$A_1$};
\node[term] (a2) at (2.0,-1.1)
    {$A_2$};
\node[term] (anm) at (2.0,-3.3)
    {$A_{n-1}$};
\node[term] (an) at (0,-4.4)
    {$A_n$};

\draw[edge] (v1) -- node[above] {$1$} (a1);
\draw[edge] (v1) -- node[left]  {$0$} (v2);
\draw[edge] (v2) -- node[above] {$1$} (a2);

\draw[edge] (v2) -- node[left,pos=.16] {$0$} (vn);
\node[fill=white,inner sep=1pt] at (0,-2.2) {$\vdots$};

\draw[edge] (vn) -- node[above] {$1$} (anm);
\draw[edge] (vn) -- node[left]  {$0$} (an);

\node[font=\scriptsize,align=left,anchor=west]
    at (2.55,-1.65)
    {each $A_i$ respects\\the order $\pi$};
\end{tikzpicture}
\caption{
The \langfam{OBDD}{\pi'} representation $B_1$ used by \Cref{thm:forgetting}
}
\label{fig:selector-obdd}
\end{figure}

\section{Queries, Transformations and Succinctness}\label{full-tables}

In this section, we report the current state of the art for queries, transformations and succinctness in tabular form. \Cref{fig:queries-transforms} summarizes the queries and transforms currently supported by the Zoo.
We formally define queries in \Cref{app:queries} and show the state of the art for query tractability in \Cref{tab:queries}.
We then define transformations in \Cref{app:transformations} and again show known transformation results in \Cref{tab:transformations}.
Finally, we include known succinctness results in \Cref{tab:succinctness}, \Cref{app:succinctness}.

\begin{figure}
    \centering%
    \resizebox{.45\textwidth}{!}{\begin{tabular}{ll|ll}
        \toprule
        \multicolumn{2}{l|}{\normalsize\textsc{Queries}} & \multicolumn{2}{l}{\normalsize\textsc{Transformations}}\\
        \midrule
        \langfmt{CO} & Consistency & \langfmt{CD} & Conditioning\\
        \langfmt{VA} & Validity & \langfmt{FO} & Forgetting\\
        \langfmt{CE} & Clausal Entailment & \langfmt{SFO} & Singleton Forgetting\\
        \langfmt{IM} & Implicant & \langfmt{$\wedge$C} & Conjunction\\
        \langfmt{EQ} & Equivalence & \langfmt{$\wedge$BC} & Bounded Conjunction\\
        \langfmt{SE} & Sentential Entailment & \langfmt{$\vee$C} & Disjunction\\
        \langfmt{CT} & Model Counting & \langfmt{$\vee$BC} & Bounded Disjunction\\
        \langfmt{ME} & Model Enumeration & \langfmt{$\neg$C} & Negation\\
    \end{tabular}}
    \caption{Queries and transformations in the Zoo.}
    \label{fig:queries-transforms}
\end{figure}

\subsection{Queries}\label{app:queries}

\begin{table}[t]
\setlength{\tabcolsep}{4pt}
\resizebox{\columnwidth}{!}{\begin{tabular}{l|cccccccc}
 & \CO & \VA & \CE & \IM & \EQ & \SE & \CT & \ME \\ \hline
\langref{NNF} & \TCZOperationNoPolyConditional & \TCZOperationNoPolyConditional & \TCZOperationNoPolyConditional & \TCZOperationNoPolyConditional & \TCZOperationNoPolyConditional & \TCZOperationNoPolyConditional & \TCZOperationNoPolyConditional & \TCZOperationNoPolyConditional \\
\langref{DNNF} & \TCZOperationPoly & \TCZOperationNoPolyConditional & \TCZOperationPoly & \TCZOperationNoPolyConditional & \TCZOperationNoPolyConditional & \TCZOperationNoPolyConditional & \TCZOperationNoPolyConditional & \TCZOperationPoly \\
\langref{nFBDD} & \TCZOperationPoly & \TCZOperationNoPolyConditional & \TCZOperationPoly & \TCZOperationNoPolyConditional & \TCZOperationNoPolyConditional & \TCZOperationNoPolyConditional & \TCZOperationNoPolyConditional & \TCZOperationPoly \\
\langref{SDNNF} & \TCZOperationPoly & \TCZOperationNoPolyConditional & \TCZOperationPoly & \TCZOperationNoPolyConditional & \TCZOperationNoPolyConditional & \TCZOperationNoPolyConditional & \TCZOperationNoPolyConditional & \TCZOperationPoly \\
\langfam{SDNNF}{T} & \TCZOperationPoly & \TCZOperationNoPolyConditional & \TCZOperationPoly & \TCZOperationNoPolyConditional & \TCZOperationNoPolyConditional & \TCZOperationNoPolyConditional & \TCZOperationNoPolyConditional & \TCZOperationPoly \\
\langref{d-DNNF} & \TCZOperationPoly & \TCZOperationPoly & \TCZOperationPoly & \TCZOperationPoly & \TCZOperationPolyConditional & \TCZOperationNoPolyConditional & \TCZOperationPoly & \TCZOperationPoly \\
\langref{nOBDD} & \TCZOperationPoly & \TCZOperationNoPolyConditional & \TCZOperationPoly & \TCZOperationNoPolyConditional & \TCZOperationNoPolyConditional & \TCZOperationNoPolyConditional & \TCZOperationNoPolyConditional & \TCZOperationPoly \\
\langfam{nOBDD}{<} & \TCZOperationPoly & \TCZOperationNoPolyConditional & \TCZOperationPoly & \TCZOperationNoPolyConditional & \TCZOperationNoPolyConditional & \TCZOperationNoPolyConditional & \TCZOperationNoPolyConditional & \TCZOperationPoly \\
\langref{uFBDD} & \TCZOperationPoly & \TCZOperationPoly & \TCZOperationPoly & \TCZOperationPoly & \TCZOperationPolyConditional & \TCZOperationNoPolyConditional & \TCZOperationPoly & \TCZOperationPoly \\
\langref{d-SDNNF} & \TCZOperationPoly & \TCZOperationPoly & \TCZOperationPoly & \TCZOperationPoly & \TCZOperationPolyConditional & \TCZOperationNoPolyConditional & \TCZOperationPoly & \TCZOperationPoly \\
\langfam{d-SDNNF}{T} & \TCZOperationPoly & \TCZOperationPoly & \TCZOperationPoly & \TCZOperationPoly & \TCZOperationPoly & \TCZOperationPoly & \TCZOperationPoly & \TCZOperationPoly \\
\langref{dec-DNNF} & \TCZOperationPoly & \TCZOperationPoly & \TCZOperationPoly & \TCZOperationPoly & \TCZOperationPolyConditional & \TCZOperationNoPolyConditional & \TCZOperationPoly & \TCZOperationPoly \\
\langref{FBDD} & \TCZOperationPoly & \TCZOperationPoly & \TCZOperationPoly & \TCZOperationPoly & \TCZOperationPolyConditional & \TCZOperationNoPolyConditional & \TCZOperationPoly & \TCZOperationPoly \\
\langref{uOBDD} & \TCZOperationPoly & \TCZOperationPoly & \TCZOperationPoly & \TCZOperationPoly & \TCZOperationPolyConditional & \TCZOperationNoPolyConditional & \TCZOperationPoly & \TCZOperationPoly \\
\langfam{uOBDD}{<} & \TCZOperationPoly & \TCZOperationPoly & \TCZOperationPoly & \TCZOperationPoly & \TCZOperationPoly & \TCZOperationPoly & \TCZOperationPoly & \TCZOperationPoly \\
\langref{SDD} & \TCZOperationPoly & \TCZOperationPoly & \TCZOperationPoly & \TCZOperationPoly & \TCZOperationPolyConditional & \TCZOperationNoPolyConditional & \TCZOperationPoly & \TCZOperationPoly \\
\langfam{SDD}{T} & \TCZOperationPoly & \TCZOperationPoly & \TCZOperationPoly & \TCZOperationPoly & \TCZOperationPoly & \TCZOperationPoly & \TCZOperationPoly & \TCZOperationPoly \\
\langref{cSDD} & \TCZOperationPoly & \TCZOperationPoly & \TCZOperationPoly & \TCZOperationPoly & \TCZOperationPolyConditional & \TCZOperationNoPolyConditional & \TCZOperationPoly & \TCZOperationPoly \\
\langfam{cSDD}{T} & \TCZOperationPoly & \TCZOperationPoly & \TCZOperationPoly & \TCZOperationPoly & \TCZOperationPoly & \TCZOperationPoly & \TCZOperationPoly & \TCZOperationPoly \\
\langref{dec-SDNNF} & \TCZOperationPoly & \TCZOperationPoly & \TCZOperationPoly & \TCZOperationPoly & \TCZOperationPolyConditional & \TCZOperationNoPolyConditional & \TCZOperationPoly & \TCZOperationPoly \\
\langfam{dec-SDNNF}{T} & \TCZOperationPoly & \TCZOperationPoly & \TCZOperationPoly & \TCZOperationPoly & \TCZOperationPoly & \TCZOperationPoly & \TCZOperationPoly & \TCZOperationPoly \\
\langref{OBDD} & \TCZOperationPoly & \TCZOperationPoly & \TCZOperationPoly & \TCZOperationPoly & \TCZOperationPoly & \TCZOperationNoPolyConditional & \TCZOperationPoly & \TCZOperationPoly \\
\langref{TDD} & \TCZOperationPoly & \TCZOperationPoly & \TCZOperationPoly & \TCZOperationPoly & \TCZOperationPolyConditional & \TCZOperationNoPolyConditional & \TCZOperationPoly & \TCZOperationPoly \\
\langfam{OBDD}{<} & \TCZOperationPoly & \TCZOperationPoly & \TCZOperationPoly & \TCZOperationPoly & \TCZOperationPoly & \TCZOperationPoly & \TCZOperationPoly & \TCZOperationPoly \\
\langfam{TDD}{T} & \TCZOperationPoly & \TCZOperationPoly & \TCZOperationPoly & \TCZOperationPoly & \TCZOperationPoly & \TCZOperationPoly & \TCZOperationPoly & \TCZOperationPoly \\
\langref{CNF} & \TCZOperationNoPolyConditional & \TCZOperationPoly & \TCZOperationNoPolyConditional & \TCZOperationPoly & \TCZOperationNoPolyConditional & \TCZOperationNoPolyConditional & \TCZOperationNoPolyConditional & \TCZOperationNoPolyConditional \\
\langref{PI} & \TCZOperationPoly & \TCZOperationPoly & \TCZOperationPoly & \TCZOperationPoly & \TCZOperationPoly & \TCZOperationPoly & \TCZOperationNoPolyConditional & \TCZOperationPoly \\
\langref{DNF} & \TCZOperationPoly & \TCZOperationNoPolyConditional & \TCZOperationPoly & \TCZOperationNoPolyConditional & \TCZOperationNoPolyConditional & \TCZOperationNoPolyConditional & \TCZOperationNoPolyConditional & \TCZOperationPoly \\
\langref{IP} & \TCZOperationPoly & \TCZOperationPoly & \TCZOperationPoly & \TCZOperationPoly & \TCZOperationPoly & \TCZOperationPoly & \TCZOperationNoPolyConditional & \TCZOperationPoly \\
\langref{MODS} & \TCZOperationPoly & \TCZOperationPoly & \TCZOperationPoly & \TCZOperationPoly & \TCZOperationPoly & \TCZOperationPoly & \TCZOperationPoly & \TCZOperationPoly \\
\end{tabular}}
\caption{Query tractability.}\label{tab:queries}
\end{table}

In this section, we briefly define the most common queries in tractable circuits.
\Cref{tab:queries} shows the full table containing known query tractability results for all 30 representation languages.
Tractable operations are denoted with a checkmark \colorbox{poly-green}{\TCZOperationPoly}; \emph{unconditionally} intractable operations with a closed circle \colorbox{neither-red}{\TCZOperationNoPoly}, and \emph{conditionally} intractable results with an open circle \colorbox{unkquasi-pink}{\TCZOperationNoPolyConditional}.
For the few \emph{conditionally tractable} results we use a checkmark with the same asterisk notation as for succinctness \colorbox{polycon-green}{\TCZOperationPolyConditional}.

\subsubsection{Consistency (\langfmt{CO}).}
Given a representation $r\in R_A$ over variables $X$ for some representation language $A=(R_A, I_A)$, return true if there exists a full variable assignment $x\in\{0,1\}^X$ such that $I_A(r)(x)=\top$, and false otherwise.
This is the same as satisfiability.

\subsubsection{Validity (\langfmt{VA}).}
Given a representation $r\in R_A$ for some representation language $A=(R_A, I_A)$, return true if $I_A(r)\equiv\top$, and false otherwise.

\subsubsection{Clausal Entailment (\langfmt{CE}).}
Given a representation $r\in R_A$ for some representation language $A=(R_A, I_A)$ and a clause $c$, return true if $I_A(r)\models c$, false otherwise.

\subsubsection{Implicant (\langfmt{IM}).}
Given a representation $r\in R_A$ for some representation language $A=(R_A, I_A)$ and a term $t$, return true if $t \models I_A(r)$, false otherwise.

\subsubsection{Equivalence (\langfmt{EQ}).}
Given two representations $r,s\in R_A$ for some representation language $A=(R_A, I_A)$, return true if $I_A(r)\equiv I_A(s)$, false otherwise.

\subsubsection{Sentential Entailment (\langfmt{SE}).}
Given two representations $r,s\in R_A$ for some representation language $A=(R_A, I_A)$, return true if $I_A(r)\models I_A(s)$, false otherwise.

\subsubsection{Model Counting (\langfmt{CT}).}
Given a representation $r\in R_A$ over variables $X$ for some representation language $A=(R_A, I_A)$, return $|\{x\in\{0,1\}^X:\ I_A(r)(x)=\top\}|$; that is, the number of models of $r$.

\subsubsection{Model Enumeration (\langfmt{ME}).}
Given a representation $r\in R_A$ over variables $X$ for some representation language $A=(R_A, I_A)$, return $\{x\in\{0,1\}^X:\ I_A(r)(x)=\top\}$. Tractability for model enumeration requires time polynomial in the combined input and output size.

\subsection{Transformations}\label{app:transformations}

We now briefly define the most common transformations in tractable circuits.
\Cref{tab:transformations} shows the full table containing known transformation tractability results for all 30 representation languages.
Tractable operations are denoted in the same way as queries: \colorbox{poly-green}{\TCZOperationPoly} if in \textrm{PTIME}; \colorbox{neither-red}{\TCZOperationNoPoly} if unconditionally intractable, \colorbox{unkquasi-pink}{\TCZOperationNoPolyConditional} if conditionally intractable.
A question mark $\colorbox{unk-gray}{\TCZOperationUnknown}$ indicates an open problem.

\subsubsection{Conditioning (\langfmt{CD}).}
Given a representation $r\in R_A$ over variables $X$ for some representation language $A=(R_A, I_A)$ and an assignment $x\in\{0,1\}^{X'}$ of $X'\subseteq X$, return a representation $s\in R_A$ such that $I_A(s)=I_A(r)|_x$; that is, every variable in $X'$ is set to its assignment in $x$ while the remaining variables are left untouched.

\subsubsection{Forgetting (\langfmt{FO}).}
Given a representation $r\in R_A$ for some representation language $A=(R_A, I_A)$ and variables $X$, return a representation $s\in R_A$ such that $I_A(s)=\exists X. I_A(r)$; that is, existentially quantify out $X$.

\subsubsection{Singleton Forgetting (\langfmt{SFO}).}
Given a representation $r\in R_A$ for some representation language $A=(R_A, I_A)$ and a variable $x$, return a representation $s\in R_A$ such that $I_A(s)=\exists x.I_A(r)$; this is equivalent to $I_A(s)=I_A(r)|_x\vee I_A(r)|_{\neg x}$.

\subsubsection{Conjunction (\langfmt{$\land$C}).}
Given a set of $n$ representations $\{r_1,r_2,\dots,r_n\}\subset R_A$ for some representation language $A=(R_A, I_A)$, return a representation $s\in R_A$ such that $I_A(s)=\bigwedge_{i=1}^n I_A(r_i)$.

\subsubsection{Bounded Conjunction (\langfmt{$\land$BC}).}
The particular case of \langfmt{$\land$C} when $n=2$.

\subsubsection{Disjunction (\langfmt{$\lor$C}).}
Given a set of $n$ representations $\{r_1,r_2,\dots,r_n\}\subset R_A$ for some representation language $A=(R_A, I_A)$, return a representation $s\in R_A$ such that $I_A(s)=\bigvee_{i=1}^n I_A(r_i)$.

\subsubsection{Bounded Disjunction (\langfmt{$\lor$BC}).}
The particular case of \langfmt{$\lor$C} when $n=2$.

\subsubsection{Negation (\langfmt{$\neg$C}).}
Given a representation $r\in R_A$ for some representation language $A=(R_A, I_A)$, return a representation $s\in R_A$ such that $I_A(s)=\neg I_A(r)$.

\begin{table}[t]
\centering
\setlength{\tabcolsep}{4pt}
\resizebox{\columnwidth}{!}{%
\begin{tabular}{l|cccccccc}
 & \CD & \FO & \SFO & \ANDC & \ANDBC & \ORC & \ORBC & \NOTC \\ \hline
\langref{NNF} & \TCZOperationPoly & \TCZOperationNoPolyConditional & \TCZOperationPoly & \TCZOperationPoly & \TCZOperationPoly & \TCZOperationPoly & \TCZOperationPoly & \TCZOperationPoly \\
\langref{DNNF} & \TCZOperationPoly & \TCZOperationPoly & \TCZOperationPoly & \TCZOperationNoPoly & \TCZOperationNoPoly & \TCZOperationPoly & \TCZOperationPoly & \TCZOperationNoPoly \\
\langref{nFBDD} & \TCZOperationPoly & \TCZOperationPoly & \TCZOperationPoly & \TCZOperationNoPoly & \TCZOperationNoPoly & \TCZOperationPoly & \TCZOperationPoly & \TCZOperationNoPoly \\
\langref{SDNNF} & \TCZOperationPoly & \TCZOperationPoly & \TCZOperationPoly & \TCZOperationNoPoly & \TCZOperationNoPoly & \TCZOperationNoPoly & \TCZOperationNoPoly & \TCZOperationNoPoly \\
\langfam{SDNNF}{T} & \TCZOperationPoly & \TCZOperationPoly & \TCZOperationPoly & \TCZOperationNoPoly & \TCZOperationPoly & \TCZOperationPoly & \TCZOperationPoly & \TCZOperationNoPoly \\
\langref{d-DNNF} & \TCZOperationPoly & \TCZOperationNoPoly & \TCZOperationNoPoly & \TCZOperationNoPoly & \TCZOperationNoPoly & \TCZOperationNoPoly & \TCZOperationNoPoly & \TCZOperationUnknown \\
\langref{nOBDD} & \TCZOperationPoly & \TCZOperationPoly & \TCZOperationPoly & \TCZOperationNoPoly & \TCZOperationNoPoly & \TCZOperationNoPoly & \TCZOperationNoPoly & \TCZOperationNoPoly \\
\langfam{nOBDD}{<} & \TCZOperationPoly & \TCZOperationPoly & \TCZOperationPoly & \TCZOperationNoPoly & \TCZOperationPoly & \TCZOperationPoly & \TCZOperationPoly & \TCZOperationNoPoly \\
\langref{uFBDD} & \TCZOperationPoly & \TCZOperationNoPoly & \TCZOperationNoPoly & \TCZOperationNoPoly & \TCZOperationNoPoly & \TCZOperationNoPoly & \TCZOperationNoPoly & \TCZOperationUnknown \\
\langref{d-SDNNF} & \TCZOperationPoly & \TCZOperationNoPoly & \TCZOperationNoPoly & \TCZOperationNoPoly & \TCZOperationNoPoly & \TCZOperationNoPoly & \TCZOperationNoPoly & \TCZOperationNoPoly \\
\langfam{d-SDNNF}{T} & \TCZOperationPoly & \TCZOperationNoPoly & \TCZOperationNoPoly & \TCZOperationNoPoly & \TCZOperationPoly & \TCZOperationNoPoly & \TCZOperationNoPoly & \TCZOperationNoPoly \\
\langref{dec-DNNF} & \TCZOperationPoly & \TCZOperationNoPoly & \TCZOperationNoPoly & \TCZOperationNoPoly & \TCZOperationNoPoly & \TCZOperationNoPoly & \TCZOperationNoPoly & \TCZOperationUnknown \\
\langref{FBDD} & \TCZOperationPoly & \TCZOperationNoPoly & \TCZOperationNoPoly & \TCZOperationNoPoly & \TCZOperationNoPoly & \TCZOperationNoPoly & \TCZOperationNoPoly & \TCZOperationPoly \\
\langref{uOBDD} & \TCZOperationPoly & \TCZOperationNoPoly & \TCZOperationNoPoly & \TCZOperationNoPoly & \TCZOperationNoPoly & \TCZOperationNoPoly & \TCZOperationNoPoly & \TCZOperationNoPoly \\
\langfam{uOBDD}{<} & \TCZOperationPoly & \TCZOperationNoPoly & \TCZOperationNoPoly & \TCZOperationNoPoly & \TCZOperationPoly & \TCZOperationNoPoly & \TCZOperationNoPoly & \TCZOperationNoPoly \\
\langref{SDD} & \TCZOperationPoly & \TCZOperationNoPoly & \TCZOperationPoly & \TCZOperationNoPoly & \TCZOperationNoPoly & \TCZOperationNoPoly & \TCZOperationNoPoly & \TCZOperationPoly \\
\langfam{SDD}{T} & \TCZOperationPoly & \TCZOperationNoPoly & \TCZOperationPoly & \TCZOperationNoPoly & \TCZOperationPoly & \TCZOperationNoPoly & \TCZOperationPoly & \TCZOperationPoly \\
\langref{cSDD} & \TCZOperationUnknown & \TCZOperationNoPoly & \TCZOperationUnknown & \TCZOperationNoPoly & \TCZOperationNoPoly & \TCZOperationNoPoly & \TCZOperationNoPoly & \TCZOperationPoly \\
\langfam{cSDD}{T} & \TCZOperationNoPoly & \TCZOperationNoPoly & \TCZOperationNoPoly & \TCZOperationNoPoly & \TCZOperationNoPoly & \TCZOperationNoPoly & \TCZOperationNoPoly & \TCZOperationPoly \\
\langref{dec-SDNNF} & \TCZOperationPoly & \TCZOperationNoPoly & \TCZOperationUnknown & \TCZOperationNoPoly & \TCZOperationNoPoly & \TCZOperationNoPoly & \TCZOperationNoPoly & \TCZOperationUnknown \\
\langfam{dec-SDNNF}{T} & \TCZOperationPoly & \TCZOperationNoPoly & \TCZOperationNoPoly & \TCZOperationNoPoly & \TCZOperationUnknown & \TCZOperationNoPoly & \TCZOperationNoPoly & \TCZOperationUnknown \\
\langref{OBDD} & \TCZOperationPoly & \TCZOperationNoPoly & \TCZOperationPoly & \TCZOperationNoPoly & \TCZOperationNoPoly & \TCZOperationNoPoly & \TCZOperationNoPoly & \TCZOperationPoly \\
\langref{TDD} & \TCZOperationPoly & \TCZOperationNoPoly & \TCZOperationPoly & \TCZOperationNoPoly & \TCZOperationNoPoly & \TCZOperationNoPoly & \TCZOperationNoPoly & \TCZOperationPoly \\
\langfam{OBDD}{<} & \TCZOperationPoly & \TCZOperationNoPoly & \TCZOperationPoly & \TCZOperationNoPoly & \TCZOperationPoly & \TCZOperationNoPoly & \TCZOperationPoly & \TCZOperationPoly \\
\langfam{TDD}{T} & \TCZOperationPoly & \TCZOperationNoPoly & \TCZOperationPoly & \TCZOperationNoPoly & \TCZOperationPoly & \TCZOperationNoPoly & \TCZOperationPoly & \TCZOperationPoly \\
\langref{CNF} & \TCZOperationPoly & \TCZOperationNoPolyConditional & \TCZOperationPoly & \TCZOperationPoly & \TCZOperationPoly & \TCZOperationNoPoly & \TCZOperationPoly & \TCZOperationNoPoly \\
\langref{PI} & \TCZOperationPoly & \TCZOperationPoly & \TCZOperationPoly & \TCZOperationNoPoly & \TCZOperationNoPoly & \TCZOperationNoPoly & \TCZOperationPoly & \TCZOperationNoPoly \\
\langref{DNF} & \TCZOperationPoly & \TCZOperationPoly & \TCZOperationPoly & \TCZOperationNoPoly & \TCZOperationPoly & \TCZOperationPoly & \TCZOperationPoly & \TCZOperationNoPoly \\
\langref{IP} & \TCZOperationPoly & \TCZOperationNoPoly & \TCZOperationNoPoly & \TCZOperationNoPoly & \TCZOperationPoly & \TCZOperationNoPoly & \TCZOperationNoPoly & \TCZOperationNoPoly \\
\langref{MODS} & \TCZOperationPoly & \TCZOperationPoly & \TCZOperationPoly & \TCZOperationNoPoly & \TCZOperationPoly & \TCZOperationNoPoly & \TCZOperationNoPoly & \TCZOperationNoPoly \\
\end{tabular}%
}
\caption{Transformation tractability.}
\label{tab:transformations}
\end{table}

\subsection{Succinctness}\label{app:succinctness}

\Cref{tab:succinctness} shows the known succinctness relations contained in the Zoo.
The labels $\tcboxmath[colback=poly-green]{\leq_p}$ and $\tcboxmath[colback=quasi-orange]{\leq_q}$ respectively represent a polynomial and quasipolynomial succinctness relationship.
An asterisk (e.g. $\tcboxmath[colback=unkquasi-pink]{\not\leq_p^*}$) indicates that the result is conditional on a widely believed, but unproven, conjecture in computer science (e.g. $\mathrm{P} \neq \mathrm{NP}$).
Label $\tcboxmath[colback=neither-red]{\not\leq_q}$ indicates known not quasipolynomial (and therefore known not polynomial).
Question marks $\colorbox{unk-gray}{?}$ represent open problems.
Similarly, \tcboxmath[colback=unkquasi-pink]{\TCZCellNoPolyUnknownQuasi} indicate known not polynomial yet unknown quasipolynomial.
This applies analogously for unknown polynomial yet known quasipolynomial results \tcboxmath[colback=quasi-orange]{\TCZCellUnknownPolyQuasi}.
Equivalent notation holds for the conditional asterisk notation.

Intuitively, a cell in row $i$ and column $j$ indicates whether $j$ can be compiled to $i$ with polynomial (\tcboxmath[colback=poly-green]{\TCZCellPoly}), quasipolynomial (\tcboxmath[colback=quasi-orange]{\TCZCellNoPolyQuasi}), or superquasipolynomial (\tcboxmath[colback=neither-red]{\TCZCellNoQuasi}) blowup.

\begin{sidewaystable*}
\setlength{\tabcolsep}{3pt}
\resizebox{\textwidth}{!}{%
\begin{tabular}{c|cccccccccccccccccccccccccccccc}
 \rotatebox{45}{\LARGE{}Languages} & \rotatebox{90}{\langref{NNF}} & \rotatebox{90}{\langref{DNNF}} & \rotatebox{90}{\langref{nFBDD}} & \rotatebox{90}{\langref{SDNNF}} & \rotatebox{90}{\langfam{SDNNF}{T}} & \rotatebox{90}{\langref{d-DNNF}} & \rotatebox{90}{\langref{nOBDD}} & \rotatebox{90}{\langfam{nOBDD}{<}} & \rotatebox{90}{\langref{uFBDD}} & \rotatebox{90}{\langref{d-SDNNF}} & \rotatebox{90}{\langfam{d-SDNNF}{T}} & \rotatebox{90}{\langref{dec-DNNF}} & \rotatebox{90}{\langref{FBDD}} & \rotatebox{90}{\langref{uOBDD}} & \rotatebox{90}{\langfam{uOBDD}{<}} & \rotatebox{90}{\langref{SDD}} & \rotatebox{90}{\langfam{SDD}{T}} & \rotatebox{90}{\langref{cSDD}} & \rotatebox{90}{\langfam{cSDD}{T}} & \rotatebox{90}{\langref{dec-SDNNF}} & \rotatebox{90}{\langfam{dec-SDNNF}{T}} & \rotatebox{90}{\langref{OBDD}} & \rotatebox{90}{\langref{TDD}} & \rotatebox{90}{\langfam{OBDD}{<}} & \rotatebox{90}{\langfam{TDD}{T}} & \rotatebox{90}{\langref{CNF}} & \rotatebox{90}{\langref{PI}} & \rotatebox{90}{\langref{DNF}} & \rotatebox{90}{\langref{IP}} & \rotatebox{90}{\langref{MODS}} \\ \hline
\langref{NNF} & \TCZCellInvalid & \TCZCellPoly & \TCZCellPoly & \TCZCellPoly & \TCZCellPoly & \TCZCellPoly & \TCZCellPoly & \TCZCellPoly & \TCZCellPoly & \TCZCellPoly & \TCZCellPoly & \TCZCellPoly & \TCZCellPoly & \TCZCellPoly & \TCZCellPoly & \TCZCellPoly & \TCZCellPoly & \TCZCellPoly & \TCZCellPoly & \TCZCellPoly & \TCZCellPoly & \TCZCellPoly & \TCZCellPoly & \TCZCellPoly & \TCZCellPoly & \TCZCellPoly & \TCZCellPoly & \TCZCellPoly & \TCZCellPoly & \TCZCellPoly \\
\langref{DNNF} & \TCZCellNoQuasi & \TCZCellInvalid & \TCZCellPoly & \TCZCellPoly & \TCZCellPoly & \TCZCellPoly & \TCZCellPoly & \TCZCellPoly & \TCZCellPoly & \TCZCellPoly & \TCZCellPoly & \TCZCellPoly & \TCZCellPoly & \TCZCellPoly & \TCZCellPoly & \TCZCellPoly & \TCZCellPoly & \TCZCellPoly & \TCZCellPoly & \TCZCellPoly & \TCZCellPoly & \TCZCellPoly & \TCZCellPoly & \TCZCellPoly & \TCZCellPoly & \TCZCellNoQuasi & \TCZCellNoQuasi & \TCZCellPoly & \TCZCellPoly & \TCZCellPoly \\
\langref{nFBDD} & \TCZCellNoQuasi & \TCZCellNoPolyQuasi & \TCZCellInvalid & \TCZCellNoPolyQuasi & \TCZCellNoPolyQuasi & \TCZCellNoPolyQuasi & \TCZCellPoly & \TCZCellPoly & \TCZCellPoly & \TCZCellNoPolyQuasi & \TCZCellNoPolyQuasi & \TCZCellNoPolyQuasi & \TCZCellPoly & \TCZCellPoly & \TCZCellPoly & \TCZCellUnknownPolyQuasi & \TCZCellUnknownPolyQuasi & \TCZCellUnknownPolyQuasi & \TCZCellUnknownPolyQuasi & \TCZCellNoPolyQuasi & \TCZCellNoPolyQuasi & \TCZCellPoly & \TCZCellUnknownPolyQuasi & \TCZCellPoly & \TCZCellUnknownPolyQuasi & \TCZCellNoQuasi & \TCZCellNoQuasi & \TCZCellPoly & \TCZCellPoly & \TCZCellPoly \\
\langref{SDNNF} & \TCZCellNoQuasi & \TCZCellNoQuasi & \TCZCellNoQuasi & \TCZCellInvalid & \TCZCellPoly & \TCZCellNoQuasi & \TCZCellPoly & \TCZCellPoly & \TCZCellNoQuasi & \TCZCellPoly & \TCZCellPoly & \TCZCellNoQuasi & \TCZCellNoQuasi & \TCZCellPoly & \TCZCellPoly & \TCZCellPoly & \TCZCellPoly & \TCZCellPoly & \TCZCellPoly & \TCZCellPoly & \TCZCellPoly & \TCZCellPoly & \TCZCellPoly & \TCZCellPoly & \TCZCellPoly & \TCZCellNoQuasi & \TCZCellNoQuasi & \TCZCellPoly & \TCZCellPoly & \TCZCellPoly \\
\langfam{SDNNF}{T} & \TCZCellNoQuasi & \TCZCellNoQuasi & \TCZCellNoQuasi & \TCZCellNoQuasi & \TCZCellInvalid & \TCZCellNoQuasi & \TCZCellNoQuasi & \TCZCellPoly & \TCZCellNoQuasi & \TCZCellNoQuasi & \TCZCellPoly & \TCZCellNoQuasi & \TCZCellNoQuasi & \TCZCellNoQuasi & \TCZCellPoly & \TCZCellNoQuasi & \TCZCellPoly & \TCZCellNoQuasi & \TCZCellPoly & \TCZCellNoQuasi & \TCZCellPoly & \TCZCellNoQuasi & \TCZCellNoQuasi & \TCZCellPoly & \TCZCellPoly & \TCZCellNoQuasi & \TCZCellNoQuasi & \TCZCellPoly & \TCZCellPoly & \TCZCellPoly \\
\langref{d-DNNF} & \TCZCellNoQuasi & \TCZCellNoQuasi & \TCZCellNoQuasi & \TCZCellNoPolyUnknownQuasiConditional & \TCZCellNoPolyUnknownQuasiConditional & \TCZCellInvalid & \TCZCellNoPolyUnknownQuasiConditional & \TCZCellNoPolyUnknownQuasiConditional & \TCZCellPoly & \TCZCellPoly & \TCZCellPoly & \TCZCellPoly & \TCZCellPoly & \TCZCellPoly & \TCZCellPoly & \TCZCellPoly & \TCZCellPoly & \TCZCellPoly & \TCZCellPoly & \TCZCellPoly & \TCZCellPoly & \TCZCellPoly & \TCZCellPoly & \TCZCellPoly & \TCZCellPoly & \TCZCellNoQuasi & \TCZCellNoQuasi & \TCZCellNoPolyUnknownQuasiConditional & \TCZCellUnknownBoth & \TCZCellPoly \\
\langref{nOBDD} & \TCZCellNoQuasi & \TCZCellNoQuasi & \TCZCellNoQuasi & \TCZCellNoPolyQuasi & \TCZCellNoPolyQuasi & \TCZCellNoQuasi & \TCZCellInvalid & \TCZCellPoly & \TCZCellNoQuasi & \TCZCellNoPolyQuasi & \TCZCellNoPolyQuasi & \TCZCellNoQuasi & \TCZCellNoQuasi & \TCZCellPoly & \TCZCellPoly & \TCZCellUnknownPolyQuasi & \TCZCellUnknownPolyQuasi & \TCZCellUnknownPolyQuasi & \TCZCellUnknownPolyQuasi & \TCZCellNoPolyQuasi & \TCZCellNoPolyQuasi & \TCZCellPoly & \TCZCellUnknownPolyQuasi & \TCZCellPoly & \TCZCellUnknownPolyQuasi & \TCZCellNoQuasi & \TCZCellNoQuasi & \TCZCellPoly & \TCZCellPoly & \TCZCellPoly \\
\langfam{nOBDD}{<} & \TCZCellNoQuasi & \TCZCellNoQuasi & \TCZCellNoQuasi & \TCZCellNoQuasi & \TCZCellNoPolyQuasi & \TCZCellNoQuasi & \TCZCellNoQuasi & \TCZCellInvalid & \TCZCellNoQuasi & \TCZCellNoQuasi & \TCZCellNoPolyQuasi & \TCZCellNoQuasi & \TCZCellNoQuasi & \TCZCellNoQuasi & \TCZCellPoly & \TCZCellNoQuasi & \TCZCellUnknownPolyQuasi & \TCZCellNoQuasi & \TCZCellUnknownPolyQuasi & \TCZCellNoQuasi & \TCZCellNoPolyQuasi & \TCZCellNoQuasi & \TCZCellNoQuasi & \TCZCellPoly & \TCZCellUnknownPolyQuasi & \TCZCellNoQuasi & \TCZCellNoQuasi & \TCZCellPoly & \TCZCellPoly & \TCZCellPoly \\
\langref{uFBDD} & \TCZCellNoQuasi & \TCZCellNoQuasi & \TCZCellNoQuasi & \TCZCellNoPolyUnknownQuasi & \TCZCellNoPolyUnknownQuasi & \TCZCellNoPolyQuasi & \TCZCellNoPolyUnknownQuasiConditional & \TCZCellNoPolyUnknownQuasiConditional & \TCZCellInvalid & \TCZCellNoPolyQuasi & \TCZCellNoPolyQuasi & \TCZCellNoPolyQuasi & \TCZCellPoly & \TCZCellPoly & \TCZCellPoly & \TCZCellUnknownPolyQuasi & \TCZCellUnknownPolyQuasi & \TCZCellUnknownPolyQuasi & \TCZCellUnknownPolyQuasi & \TCZCellNoPolyQuasi & \TCZCellNoPolyQuasi & \TCZCellPoly & \TCZCellUnknownPolyQuasi & \TCZCellPoly & \TCZCellUnknownPolyQuasi & \TCZCellNoQuasi & \TCZCellNoQuasi & \TCZCellNoPolyUnknownQuasiConditional & \TCZCellUnknownBoth & \TCZCellPoly \\
\langref{d-SDNNF} & \TCZCellNoQuasi & \TCZCellNoQuasi & \TCZCellNoQuasi & \TCZCellNoQuasi & \TCZCellNoQuasi & \TCZCellNoQuasi & \TCZCellNoQuasi & \TCZCellNoQuasi & \TCZCellNoQuasi & \TCZCellInvalid & \TCZCellPoly & \TCZCellNoQuasi & \TCZCellNoQuasi & \TCZCellPoly & \TCZCellPoly & \TCZCellPoly & \TCZCellPoly & \TCZCellPoly & \TCZCellPoly & \TCZCellPoly & \TCZCellPoly & \TCZCellPoly & \TCZCellPoly & \TCZCellPoly & \TCZCellPoly & \TCZCellNoQuasi & \TCZCellNoQuasi & \TCZCellNoQuasi & \TCZCellUnknownBoth & \TCZCellPoly \\
\langfam{d-SDNNF}{T} & \TCZCellNoQuasi & \TCZCellNoQuasi & \TCZCellNoQuasi & \TCZCellNoQuasi & \TCZCellNoQuasi & \TCZCellNoQuasi & \TCZCellNoQuasi & \TCZCellNoQuasi & \TCZCellNoQuasi & \TCZCellNoQuasi & \TCZCellInvalid & \TCZCellNoQuasi & \TCZCellNoQuasi & \TCZCellNoQuasi & \TCZCellPoly & \TCZCellNoQuasi & \TCZCellPoly & \TCZCellNoQuasi & \TCZCellPoly & \TCZCellNoQuasi & \TCZCellPoly & \TCZCellNoQuasi & \TCZCellNoQuasi & \TCZCellPoly & \TCZCellPoly & \TCZCellNoQuasi & \TCZCellNoQuasi & \TCZCellNoQuasi & \TCZCellUnknownBoth & \TCZCellPoly \\
\langref{dec-DNNF} & \TCZCellNoQuasi & \TCZCellNoQuasi & \TCZCellNoQuasi & \TCZCellNoQuasi & \TCZCellNoQuasi & \TCZCellNoQuasi & \TCZCellNoQuasi & \TCZCellNoQuasi & \TCZCellNoQuasi & \TCZCellNoQuasi & \TCZCellNoQuasi & \TCZCellInvalid & \TCZCellPoly & \TCZCellNoQuasi & \TCZCellNoQuasi & \TCZCellNoQuasi & \TCZCellNoQuasi & \TCZCellNoQuasi & \TCZCellNoQuasi & \TCZCellPoly & \TCZCellPoly & \TCZCellPoly & \TCZCellUnknownBoth & \TCZCellPoly & \TCZCellUnknownBoth & \TCZCellNoQuasi & \TCZCellNoQuasi & \TCZCellNoQuasi & \TCZCellNoQuasi & \TCZCellPoly \\
\langref{FBDD} & \TCZCellNoQuasi & \TCZCellNoQuasi & \TCZCellNoQuasi & \TCZCellNoQuasi & \TCZCellNoQuasi & \TCZCellNoQuasi & \TCZCellNoQuasi & \TCZCellNoQuasi & \TCZCellNoQuasi & \TCZCellNoQuasi & \TCZCellNoQuasi & \TCZCellNoPolyQuasi & \TCZCellInvalid & \TCZCellNoQuasi & \TCZCellNoQuasi & \TCZCellNoQuasi & \TCZCellNoQuasi & \TCZCellNoQuasi & \TCZCellNoQuasi & \TCZCellNoPolyQuasi & \TCZCellNoPolyQuasi & \TCZCellPoly & \TCZCellUnknownBoth & \TCZCellPoly & \TCZCellUnknownBoth & \TCZCellNoQuasi & \TCZCellNoQuasi & \TCZCellNoQuasi & \TCZCellNoQuasi & \TCZCellPoly \\
\langref{uOBDD} & \TCZCellNoQuasi & \TCZCellNoQuasi & \TCZCellNoQuasi & \TCZCellNoQuasi & \TCZCellNoQuasi & \TCZCellNoQuasi & \TCZCellNoQuasi & \TCZCellNoQuasi & \TCZCellNoQuasi & \TCZCellNoPolyQuasi & \TCZCellNoPolyQuasi & \TCZCellNoQuasi & \TCZCellNoQuasi & \TCZCellInvalid & \TCZCellPoly & \TCZCellUnknownPolyQuasi & \TCZCellUnknownPolyQuasi & \TCZCellUnknownPolyQuasi & \TCZCellUnknownPolyQuasi & \TCZCellNoPolyQuasi & \TCZCellNoPolyQuasi & \TCZCellPoly & \TCZCellUnknownPolyQuasi & \TCZCellPoly & \TCZCellUnknownPolyQuasi & \TCZCellNoQuasi & \TCZCellNoQuasi & \TCZCellNoQuasi & \TCZCellUnknownBoth & \TCZCellPoly \\
\langfam{uOBDD}{<} & \TCZCellNoQuasi & \TCZCellNoQuasi & \TCZCellNoQuasi & \TCZCellNoQuasi & \TCZCellNoQuasi & \TCZCellNoQuasi & \TCZCellNoQuasi & \TCZCellNoQuasi & \TCZCellNoQuasi & \TCZCellNoQuasi & \TCZCellNoPolyQuasi & \TCZCellNoQuasi & \TCZCellNoQuasi & \TCZCellNoQuasi & \TCZCellInvalid & \TCZCellNoQuasi & \TCZCellUnknownPolyQuasi & \TCZCellNoQuasi & \TCZCellUnknownPolyQuasi & \TCZCellNoQuasi & \TCZCellNoPolyQuasi & \TCZCellNoQuasi & \TCZCellNoQuasi & \TCZCellPoly & \TCZCellUnknownPolyQuasi & \TCZCellNoQuasi & \TCZCellNoQuasi & \TCZCellNoQuasi & \TCZCellUnknownBoth & \TCZCellPoly \\
\langref{SDD} & \TCZCellNoQuasi & \TCZCellNoQuasi & \TCZCellNoQuasi & \TCZCellNoQuasi & \TCZCellNoQuasi & \TCZCellNoQuasi & \TCZCellNoQuasi & \TCZCellNoQuasi & \TCZCellNoQuasi & \TCZCellNoPolyUnknownQuasi & \TCZCellNoPolyUnknownQuasi & \TCZCellNoQuasi & \TCZCellNoQuasi & \TCZCellNoPolyUnknownQuasi & \TCZCellNoPolyUnknownQuasi & \TCZCellInvalid & \TCZCellPoly & \TCZCellPoly & \TCZCellPoly & \TCZCellUnknownBoth & \TCZCellUnknownBoth & \TCZCellPoly & \TCZCellPoly & \TCZCellPoly & \TCZCellPoly & \TCZCellNoQuasi & \TCZCellNoQuasi & \TCZCellNoQuasi & \TCZCellUnknownBoth & \TCZCellPoly \\
\langfam{SDD}{T} & \TCZCellNoQuasi & \TCZCellNoQuasi & \TCZCellNoQuasi & \TCZCellNoQuasi & \TCZCellNoQuasi & \TCZCellNoQuasi & \TCZCellNoQuasi & \TCZCellNoQuasi & \TCZCellNoQuasi & \TCZCellNoQuasi & \TCZCellNoPolyUnknownQuasi & \TCZCellNoQuasi & \TCZCellNoQuasi & \TCZCellNoQuasi & \TCZCellNoPolyUnknownQuasi & \TCZCellNoQuasi & \TCZCellInvalid & \TCZCellNoQuasi & \TCZCellPoly & \TCZCellNoQuasi & \TCZCellUnknownBoth & \TCZCellNoQuasi & \TCZCellNoQuasi & \TCZCellPoly & \TCZCellPoly & \TCZCellNoQuasi & \TCZCellNoQuasi & \TCZCellNoQuasi & \TCZCellUnknownBoth & \TCZCellPoly \\
\langref{cSDD} & \TCZCellNoQuasi & \TCZCellNoQuasi & \TCZCellNoQuasi & \TCZCellNoQuasi & \TCZCellNoQuasi & \TCZCellNoQuasi & \TCZCellNoQuasi & \TCZCellNoQuasi & \TCZCellNoQuasi & \TCZCellNoPolyUnknownQuasi & \TCZCellNoPolyUnknownQuasi & \TCZCellNoQuasi & \TCZCellNoQuasi & \TCZCellNoPolyUnknownQuasi & \TCZCellNoPolyUnknownQuasi & \TCZCellUnknownBoth & \TCZCellUnknownBoth & \TCZCellInvalid & \TCZCellPoly & \TCZCellUnknownBoth & \TCZCellUnknownBoth & \TCZCellPoly & \TCZCellUnknownBoth & \TCZCellPoly & \TCZCellUnknownBoth & \TCZCellNoQuasi & \TCZCellNoQuasi & \TCZCellNoQuasi & \TCZCellUnknownBoth & \TCZCellPoly \\
\langfam{cSDD}{T} & \TCZCellNoQuasi & \TCZCellNoQuasi & \TCZCellNoQuasi & \TCZCellNoQuasi & \TCZCellNoQuasi & \TCZCellNoQuasi & \TCZCellNoQuasi & \TCZCellNoQuasi & \TCZCellNoQuasi & \TCZCellNoQuasi & \TCZCellNoPolyUnknownQuasi & \TCZCellNoQuasi & \TCZCellNoQuasi & \TCZCellNoQuasi & \TCZCellNoPolyUnknownQuasi & \TCZCellNoQuasi & \TCZCellUnknownBoth & \TCZCellNoQuasi & \TCZCellInvalid & \TCZCellNoQuasi & \TCZCellUnknownBoth & \TCZCellNoQuasi & \TCZCellNoQuasi & \TCZCellPoly & \TCZCellUnknownBoth & \TCZCellNoQuasi & \TCZCellNoQuasi & \TCZCellNoQuasi & \TCZCellUnknownBoth & \TCZCellPoly \\
\langref{dec-SDNNF} & \TCZCellNoQuasi & \TCZCellNoQuasi & \TCZCellNoQuasi & \TCZCellNoQuasi & \TCZCellNoQuasi & \TCZCellNoQuasi & \TCZCellNoQuasi & \TCZCellNoQuasi & \TCZCellNoQuasi & \TCZCellNoQuasi & \TCZCellNoQuasi & \TCZCellNoQuasi & \TCZCellNoQuasi & \TCZCellNoQuasi & \TCZCellNoQuasi & \TCZCellNoQuasi & \TCZCellNoQuasi & \TCZCellNoQuasi & \TCZCellNoQuasi & \TCZCellInvalid & \TCZCellPoly & \TCZCellPoly & \TCZCellUnknownBoth & \TCZCellPoly & \TCZCellUnknownBoth & \TCZCellNoQuasi & \TCZCellNoQuasi & \TCZCellNoQuasi & \TCZCellNoQuasi & \TCZCellPoly \\
\langfam{dec-SDNNF}{T} & \TCZCellNoQuasi & \TCZCellNoQuasi & \TCZCellNoQuasi & \TCZCellNoQuasi & \TCZCellNoQuasi & \TCZCellNoQuasi & \TCZCellNoQuasi & \TCZCellNoQuasi & \TCZCellNoQuasi & \TCZCellNoQuasi & \TCZCellNoQuasi & \TCZCellNoQuasi & \TCZCellNoQuasi & \TCZCellNoQuasi & \TCZCellNoQuasi & \TCZCellNoQuasi & \TCZCellNoQuasi & \TCZCellNoQuasi & \TCZCellNoQuasi & \TCZCellNoQuasi & \TCZCellInvalid & \TCZCellNoQuasi & \TCZCellNoQuasi & \TCZCellPoly & \TCZCellUnknownBoth & \TCZCellNoQuasi & \TCZCellNoQuasi & \TCZCellNoQuasi & \TCZCellNoQuasi & \TCZCellPoly \\
\langref{OBDD} & \TCZCellNoQuasi & \TCZCellNoQuasi & \TCZCellNoQuasi & \TCZCellNoQuasi & \TCZCellNoQuasi & \TCZCellNoQuasi & \TCZCellNoQuasi & \TCZCellNoQuasi & \TCZCellNoQuasi & \TCZCellNoQuasi & \TCZCellNoQuasi & \TCZCellNoQuasi & \TCZCellNoQuasi & \TCZCellNoQuasi & \TCZCellNoQuasi & \TCZCellNoQuasi & \TCZCellNoQuasi & \TCZCellNoQuasi & \TCZCellNoQuasi & \TCZCellNoQuasi & \TCZCellNoPolyUnknownQuasi & \TCZCellInvalid & \TCZCellNoPolyUnknownQuasi & \TCZCellPoly & \TCZCellNoPolyUnknownQuasi & \TCZCellNoQuasi & \TCZCellNoQuasi & \TCZCellNoQuasi & \TCZCellNoQuasi & \TCZCellPoly \\
\langref{TDD} & \TCZCellNoQuasi & \TCZCellNoQuasi & \TCZCellNoQuasi & \TCZCellNoQuasi & \TCZCellNoQuasi & \TCZCellNoQuasi & \TCZCellNoQuasi & \TCZCellNoQuasi & \TCZCellNoQuasi & \TCZCellNoPolyUnknownQuasi & \TCZCellNoPolyUnknownQuasi & \TCZCellNoQuasi & \TCZCellNoQuasi & \TCZCellNoPolyUnknownQuasi & \TCZCellNoPolyUnknownQuasi & \TCZCellUnknownBoth & \TCZCellUnknownBoth & \TCZCellUnknownBoth & \TCZCellUnknownBoth & \TCZCellUnknownBoth & \TCZCellUnknownBoth & \TCZCellPoly & \TCZCellInvalid & \TCZCellPoly & \TCZCellPoly & \TCZCellNoQuasi & \TCZCellNoQuasi & \TCZCellNoQuasi & \TCZCellUnknownBoth & \TCZCellPoly \\
\langfam{OBDD}{<} & \TCZCellNoQuasi & \TCZCellNoQuasi & \TCZCellNoQuasi & \TCZCellNoQuasi & \TCZCellNoQuasi & \TCZCellNoQuasi & \TCZCellNoQuasi & \TCZCellNoQuasi & \TCZCellNoQuasi & \TCZCellNoQuasi & \TCZCellNoQuasi & \TCZCellNoQuasi & \TCZCellNoQuasi & \TCZCellNoQuasi & \TCZCellNoQuasi & \TCZCellNoQuasi & \TCZCellNoQuasi & \TCZCellNoQuasi & \TCZCellNoQuasi & \TCZCellNoQuasi & \TCZCellNoQuasi & \TCZCellNoQuasi & \TCZCellNoQuasi & \TCZCellInvalid & \TCZCellNoPolyUnknownQuasi & \TCZCellNoQuasi & \TCZCellNoQuasi & \TCZCellNoQuasi & \TCZCellNoQuasi & \TCZCellPoly \\
\langfam{TDD}{T} & \TCZCellNoQuasi & \TCZCellNoQuasi & \TCZCellNoQuasi & \TCZCellNoQuasi & \TCZCellNoQuasi & \TCZCellNoQuasi & \TCZCellNoQuasi & \TCZCellNoQuasi & \TCZCellNoQuasi & \TCZCellNoQuasi & \TCZCellNoPolyUnknownQuasi & \TCZCellNoQuasi & \TCZCellNoQuasi & \TCZCellNoQuasi & \TCZCellNoPolyUnknownQuasi & \TCZCellNoQuasi & \TCZCellUnknownBoth & \TCZCellNoQuasi & \TCZCellUnknownBoth & \TCZCellNoQuasi & \TCZCellUnknownBoth & \TCZCellNoQuasi & \TCZCellNoQuasi & \TCZCellPoly & \TCZCellInvalid & \TCZCellNoQuasi & \TCZCellNoQuasi & \TCZCellNoQuasi & \TCZCellUnknownBoth & \TCZCellPoly \\
\langref{CNF} & \TCZCellNoQuasi & \TCZCellNoQuasi & \TCZCellNoQuasi & \TCZCellNoQuasi & \TCZCellNoQuasi & \TCZCellNoQuasi & \TCZCellNoQuasi & \TCZCellNoQuasi & \TCZCellNoQuasi & \TCZCellNoQuasi & \TCZCellNoQuasi & \TCZCellNoQuasi & \TCZCellNoQuasi & \TCZCellNoQuasi & \TCZCellNoQuasi & \TCZCellNoQuasi & \TCZCellNoQuasi & \TCZCellNoQuasi & \TCZCellNoQuasi & \TCZCellNoQuasi & \TCZCellNoQuasi & \TCZCellNoQuasi & \TCZCellNoQuasi & \TCZCellNoQuasi & \TCZCellNoQuasi & \TCZCellInvalid & \TCZCellPoly & \TCZCellNoQuasi & \TCZCellNoQuasi & \TCZCellPoly \\
\langref{PI} & \TCZCellNoQuasi & \TCZCellNoQuasi & \TCZCellNoQuasi & \TCZCellNoQuasi & \TCZCellNoQuasi & \TCZCellNoQuasi & \TCZCellNoQuasi & \TCZCellNoQuasi & \TCZCellNoQuasi & \TCZCellNoQuasi & \TCZCellNoQuasi & \TCZCellNoQuasi & \TCZCellNoQuasi & \TCZCellNoQuasi & \TCZCellNoQuasi & \TCZCellNoQuasi & \TCZCellNoQuasi & \TCZCellNoQuasi & \TCZCellNoQuasi & \TCZCellNoQuasi & \TCZCellNoQuasi & \TCZCellNoQuasi & \TCZCellNoQuasi & \TCZCellNoQuasi & \TCZCellNoQuasi & \TCZCellNoQuasi & \TCZCellInvalid & \TCZCellNoQuasi & \TCZCellNoQuasi & \TCZCellNoPolyUnknownQuasi \\
\langref{DNF} & \TCZCellNoQuasi & \TCZCellNoQuasi & \TCZCellNoQuasi & \TCZCellNoQuasi & \TCZCellNoQuasi & \TCZCellNoQuasi & \TCZCellNoQuasi & \TCZCellNoQuasi & \TCZCellNoQuasi & \TCZCellNoQuasi & \TCZCellNoQuasi & \TCZCellNoQuasi & \TCZCellNoQuasi & \TCZCellNoQuasi & \TCZCellNoQuasi & \TCZCellNoQuasi & \TCZCellNoQuasi & \TCZCellNoQuasi & \TCZCellNoQuasi & \TCZCellNoQuasi & \TCZCellNoQuasi & \TCZCellNoQuasi & \TCZCellNoQuasi & \TCZCellNoQuasi & \TCZCellNoQuasi & \TCZCellNoQuasi & \TCZCellNoQuasi & \TCZCellInvalid & \TCZCellPoly & \TCZCellPoly \\
\langref{IP} & \TCZCellNoQuasi & \TCZCellNoQuasi & \TCZCellNoQuasi & \TCZCellNoQuasi & \TCZCellNoQuasi & \TCZCellNoQuasi & \TCZCellNoQuasi & \TCZCellNoQuasi & \TCZCellNoQuasi & \TCZCellNoQuasi & \TCZCellNoQuasi & \TCZCellNoQuasi & \TCZCellNoQuasi & \TCZCellNoQuasi & \TCZCellNoQuasi & \TCZCellNoQuasi & \TCZCellNoQuasi & \TCZCellNoQuasi & \TCZCellNoQuasi & \TCZCellNoQuasi & \TCZCellNoQuasi & \TCZCellNoQuasi & \TCZCellNoQuasi & \TCZCellNoQuasi & \TCZCellNoQuasi & \TCZCellNoQuasi & \TCZCellNoQuasi & \TCZCellNoQuasi & \TCZCellInvalid & \TCZCellPoly \\
\langref{MODS} & \TCZCellNoQuasi & \TCZCellNoQuasi & \TCZCellNoQuasi & \TCZCellNoQuasi & \TCZCellNoQuasi & \TCZCellNoQuasi & \TCZCellNoQuasi & \TCZCellNoQuasi & \TCZCellNoQuasi & \TCZCellNoQuasi & \TCZCellNoQuasi & \TCZCellNoQuasi & \TCZCellNoQuasi & \TCZCellNoQuasi & \TCZCellNoQuasi & \TCZCellNoQuasi & \TCZCellNoQuasi & \TCZCellNoQuasi & \TCZCellNoQuasi & \TCZCellNoQuasi & \TCZCellNoQuasi & \TCZCellNoQuasi & \TCZCellNoQuasi & \TCZCellNoQuasi & \TCZCellNoQuasi & \TCZCellNoQuasi & \TCZCellNoQuasi & \TCZCellNoQuasi & \TCZCellNoQuasi & \TCZCellInvalid \\
\end{tabular}%
}
\caption{Succinctness relations.}\label{tab:succinctness}
\end{sidewaystable*}

\end{document}